%% file: paper.tex
\PassOptionsToPackage{dvipsnames}{xcolor}
\documentclass[]{fairmeta}

\usepackage{amsmath}
\usepackage{amssymb}
\usepackage{xspace}
\usepackage{multicol}
\usepackage{makecell}
\input{preamble} %

\renewcommand{\cutone}{}
\renewcommand{\cuttwo}{}

\let\cite\citep

\NewCommandCopy{\metaorigincludegraphics}{\includegraphics}
\NewDocumentCommand{\metanarrowincludegraphics}{s O{} m}{{%
  \setlength{\linewidth}{0.62\textwidth}%
  \IfBooleanTF{#1}{\metaorigincludegraphics*[#2]{#3}}{\metaorigincludegraphics[#2]{#3}}}}
\AtBeginEnvironment{figure}{\let\includegraphics\metanarrowincludegraphics}

\newcount\metasupppage
\newcommand{\maketitlesupplementary}{\setcounter{page}{\the\metasupppage}\beginappendix}

\newcommand{\modelname}{MEO-WM}

\title{MEO-WM: Multi-view Efficiency-Oriented World Model for Better Zero-Shot Robotic Planning}

\author[1,2,*]{Yiwei Lyu}
\author[1]{Stefano Ambrogio}
\author[1]{Ziyun Li}
\author[1]{Anxhelo Diko}
\author[2]{Honglak Lee}
\author[2]{Todd C. Hollon}
\author[1]{Chiao Liu}
\author[1]{Barbara De Salvo}
\author[1]{Jieyu Lin}

\affiliation[1]{Meta Reality Labs}
\affiliation[2]{University of Michigan}

\contribution[*]{Work done at Meta}

\abstract{Zero-shot robotic planning with latent world models is a promising approach towards enabling manipulation without task-specific training. Existing approaches typically rely on a single camera view, limiting the precision of three-dimensional perception and robustness to occlusion. Extending these models to multiple views can improve planning accuracy, but substantially increases computational cost, making repeated world-model inference prohibitively expensive. In this work, we introduce Multi-view Efficiency-Oriented World Model (\modelname{}), an efficient action-conditioned V-JEPA-based world model that jointly predicts future representations of multiple camera views using a computationally efficient predictor architecture. \modelname{} achieves approximately 6$\times$ lower predictor FLOPs than a naive three-view extension of V-JEPA-AC baseline, while requiring 2$\times$ less predictor computation than the original single-view V-JEPA-AC. Extensive experiments on both simulated and real-world robotic environments demonstrate that \modelname{} maintains strong planning accuracy and task success rates while reducing inference latency. Furthermore, we introduce Dynamic View Weighting (DVW), which adaptively adjusts the relative contributions of individual views to the planning objective to enable non-greedy, U-shaped manipulation trajectories without explicitly specified intermediate subgoals or hierarchical planning. Together, our results demonstrate that \modelname{} can simultaneously improve planning accuracy, computational efficiency, and task-solving capabilities for zero-shot robotic manipulation.}

\date{\today}

\begin{document}

\maketitle

\input{sec/1_intro}

\input{sec/2_background}

\input{sec/3_methodology}

\input{sec/4_experiments}

\input{sec/5_dvw}

\input{sec/6_conclusions}

\clearpage
\newpage
\bibliographystyle{assets/plainnat}
\bibliography{main}

\clearpage
\newpage
\metasupppage=\value{page}
\input{sec/X_suppl}

\end{document}

%% file: preamble.tex
\usepackage{algorithm}
\usepackage{algpseudocode}

\newcommand{\cutone}{\vspace{-0.9mm}}
\newcommand{\cuttwo}{\vspace{-2mm}}

%% file: sec/1_intro.tex
\cutone
\cuttwo
\cuttwo
\section{Introduction}
\label{sec:intro}
\cutone

An important goal in robotics is to enable agents to adapt to new tasks and environments without task-specific training or data collection, and one promising approach is zero-shot planning via world models. World models are predictive models that capture environment dynamics and predict future world states given current observations and actions~\cite{hou2026worldmodel}, and they achieve zero-shot planning typically by evaluating many candidate action sequences by repeatedly rolling them forward through the world model and selecting actions whose predicted futures best match a desired goal. 

Visual world models for planning can broadly be divided into two categories: generative and latent. Generative world models like Cosmos~\cite{nvidia2025cosmos} explicitly synthesize images or videos and their computation cost becomes prohibitive during zero-shot planning. Latent world models like V-JEPA-AC~\cite{vjepa2} predict future states directly in latent space and can reduce the computation cost by over an order of magnitude while still supporting zero-shot manipulation in previously unseen environments. Two limitations still remain for zero-shot planning with latent world models: (1) Many existing latent world models support only a single camera view, resulting in limitations such as incomplete 3D information, potential object occlusion, and insufficient close-up visual details. Extending to multiple camera views~\cite{duetdino,zholus2026robojepa} substantially increases computational cost and planning latency. 
For real-world deployment, planning quality must be balanced with inference latency. Optimization methods like Cross Entropy Method (CEM)~\cite{rubinstein1997optimization} commonly used in zero-shot planning ~\cite{vjepa2,zhou2025dinowm,zholus2026robojepa,duetdino,zhang2026hierarchical}  require large number of iterations of world model predictions for planning. The computational cost of the world model prediction thus becomes a critical constraint. (2) Another known limitation of zero-shot robotics planning with latent world models is that it is challenging to plan non-greedy U-shaped trajectories (e.g. pick-and-place tasks)~\cite{zhang2026hierarchical,vjepa2} directly without subgoals. Recent alternative approaches (e.g. Hierarchical World Model~\cite{zhang2026hierarchical}) incur significant increase in computation and complexity. Therefore, enabling latent world models to solve U-shaped tasks zero-shot with low computational overhead remains a challenge.

\begin{figure*}
    \centering
    \includegraphics[width=\linewidth]{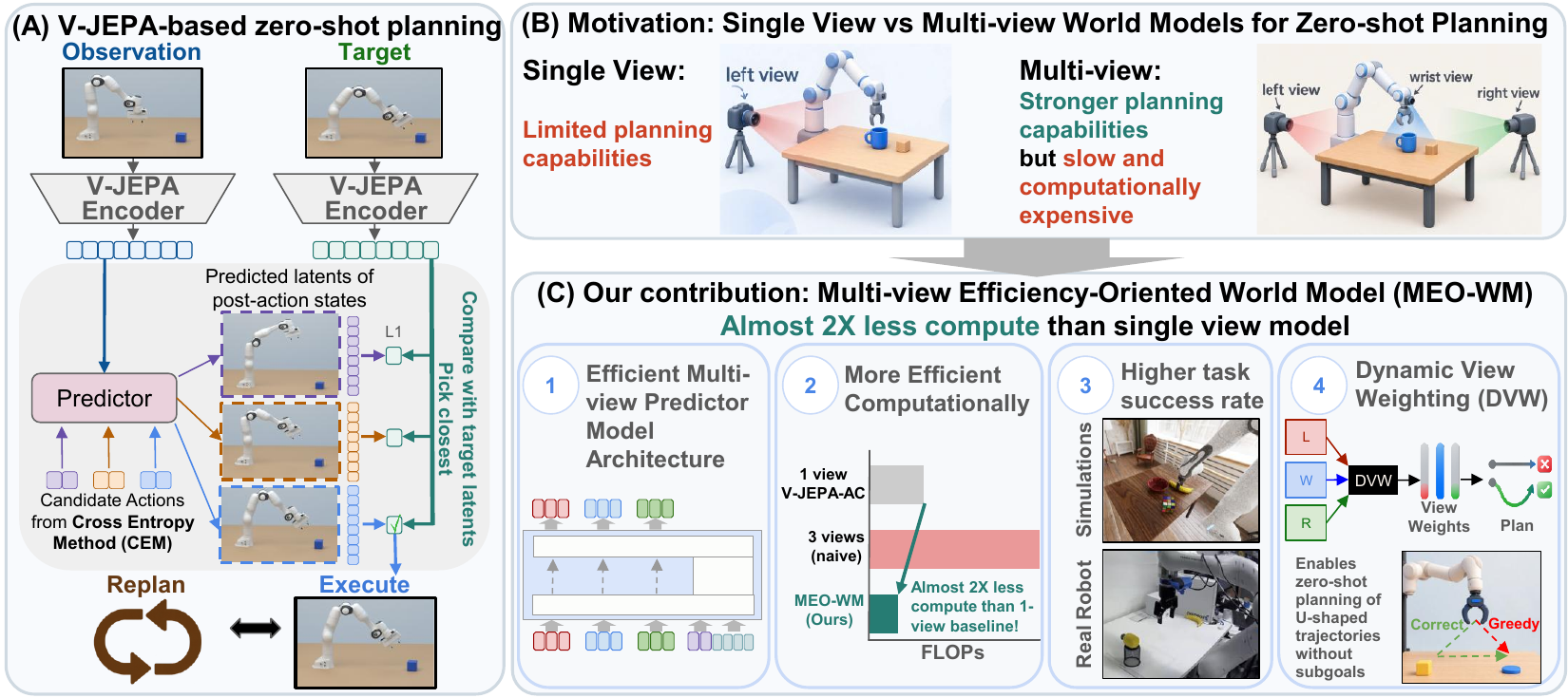}
    \cuttwo
    \cuttwo
    \cuttwo

    \caption{\textbf{Overview of~\modelname{} for efficient multi-view zero-shot robotic planning}. (A) V-JEPA-based zero-shot planning evaluates candidate actions by comparing predicted future latent representations with the encoded goal, then executes the selected action and repeats. (B) Many existing latent world models for zero-shot planning rely on a single view, which has limited planning capabilities. Naively extending world models to multiple views yields stronger planning capabilities but substantially increases computational cost. (C) We introduce \modelname{}, an efficient multi-view world model. Through an efficient predictor architecture, \modelname{} requires less computation than the single-view V-JEPA-AC baseline, while achieving higher task success rates. We further introduce Dynamic View Weighting (DVW), which adaptively reweights view-specific errors in the planning objective to enable planning non-greedy, U-shaped trajectories without explicit intermediate subgoals or hierarchical planning.}
    \label{fig:placeholder}
    \cuttwo
\end{figure*}

To address the first limitation, we propose \textbf{Multi-view Efficiency-Oriented World Model (\modelname{})}, a computationally efficient action-conditioned V-JEPA-based world model that jointly processes multiple camera views and predicts the future representations of all camera views in latent space.
\modelname{} achieves superior computational efficiency through our novel token-efficient predictor architecture, where a compressor layer reduces the amount of tokens that passes through the majority of ViT layers and a final decompressor layer uses the compressed tokens to predict future representations for all visual tokens. 
A straightforward three-view extension of V-JEPA-AC substantially increases predictor computation, whereas \modelname{} reduces predictor FLOPs by approximately \textbf{$6\times$} relative to this naive extension and is \textbf{almost 2$\times$ less compute} than the single-view V-JEPA-AC baseline. We evaluate \modelname{} against single-view V-JEPA-AC on one-step action prediction, simulated robotic manipulation, and real-world Franka FR3 experiments spanning tasks with varying difficulty, spatial-precision requirements, and visual occlusion. Across these settings, \modelname{} substantially improves task success and control stability (48.5\% improvement in success rate over 200 randomly generated simulated tasks) while simultaneously reducing predictor FLOPs and overall planning latency.

To address the second limitation, we further propose \textbf{Dynamic View Weighting (DVW)}, a novel lightweight extension that enables \modelname{} to plan non-greedy trajectories and complete common U-shaped tasks like pick-and-place. DVW controls each view's relative contributions to the goal-conditioned energy function at inference time, which reshapes the planning energy landscape and allows non-greedy behavior. Combining DVW with \modelname{} obtains non-greedy behavior directly without explicit subgoal guidance or an additional hierarchical planning stage, achieving success rates of 60\%-80\%  in grasp-and-move tasks (compared to 0\%-20\% without DVW), while retaining low computation cost.

Our main contributions are:
\begin{itemize}
\item We introduce \modelname{}, a multi-view  latent world model that is computationally efficient due to our novel token-efficient predictor architecture design. \modelname{} requires approximately $6\times$ fewer predictor FLOPs than a naive three-view extension and $2\times$ fewer FLOPs than the single-view V-JEPA-AC baseline.
\item We empirically demonstrate that \modelname{} maintains strong performance despite lower computation cost. Across action prediction evaluation on DROID~\cite{droid} and extensive simulated and real-robot experiments, \modelname{} consistently outperforms baselines.
\item We propose Dynamic View Weighting (DVW), a novel lightweight extension that enables \modelname{} to perform non-greedy zero-shot planning. We empirically show that \modelname+DVW can plan U-shaped manipulation trajectories with high success rates without explicit intermediate subgoals or multi-stage hierarchical planning.

\end{itemize}

%% file: sec/2_background.tex
\cutone
\section{Related Work}
\label{sec:background}
\cutone

\subsection{Generative and Latent World Models}
\cutone

World models learn predictive dynamics of the environment to support planning and control. Early approaches~\cite{ha2018worldmodels,hafner2019planet,hafner2020dreamer} demonstrated the effectiveness of learned dynamics, including latent-space planning and policy learning. More recent generative world models such as Cosmos~\cite{nvidia2025cosmos} enable high-fidelity video prediction, but explicitly generating future visual observations can incur substantial computational overhead during planning. An alternative is to predict future states directly in learned visual representation spaces, avoiding repeated image generation. Self-supervised representation learning methods, including DINO~\cite{caron2021emerging,oquab2023dinov2} and JEPA~\cite{assran2023ijepa,bardes2024vjepa}, provide foundations for such latent prediction. DINO-WM~\cite{zhou2025dinowm} leverages pretrained DINOv2 features for zero-shot latent-space planning, while LeWM~\cite{maes2026lewm} learns compact representations end-to-end for computationally efficient planning. V-JEPA-AC~\cite{vjepa2} extends latent world-model planning to real-world robotic manipulation, while subsequent works advance dense visual representations~\cite{vjepa21}, world-model architectures and planning strategies~\cite{terver2025physicalplanning}, and latent geometry for planning~\cite{wang2026straightening}. Building on these advances, we investigate computationally efficient latent world models for zero-shot robotic planning.

\begin{figure*}
    \centering
    \includegraphics[width=0.995\linewidth]{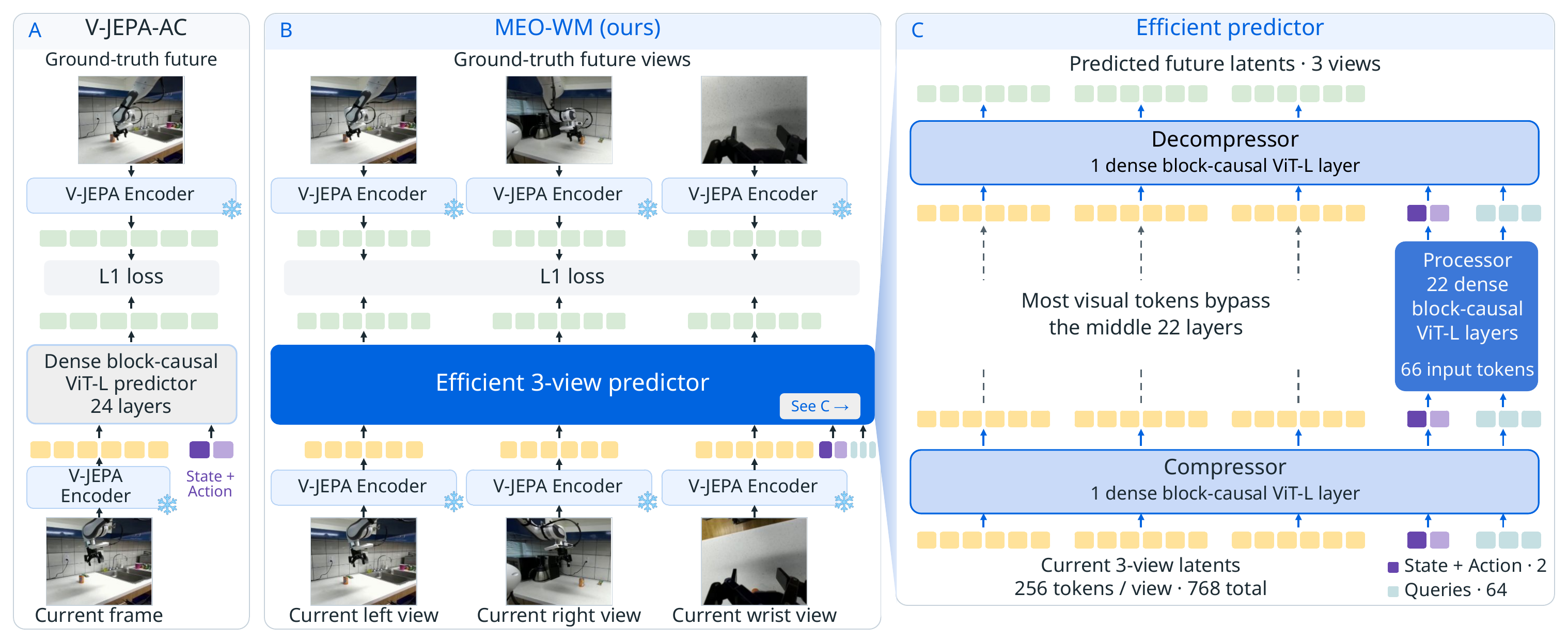}
    \cuttwo
    
    \cutone
    \caption{\textbf{An illustration of \modelname's methodology.} \modelname{} adapts V-JEPA-AC~\cite{vjepa2}'s training pipeline to support 3 input views. The predictor reduces computational cost by first aggregating visual information into a compact set of query tokens. Only the query, state, and action tokens are processed by the middle layers, while the visual tokens bypass these layers. A final decompressor layer uses the processed representations to update the visual tokens and predict future latent representations. For simplicity, only one timestep is illustrated, although all ViT layers in \modelname{} employ temporally block-causal attention.}
    \label{fig:method}
    \cuttwo
\end{figure*}

\cutone
\subsection{Multi-View World Models}
\cutone

Multiple camera views provide complementary spatial information for robotic manipulation. Multi-view world models such as Ctrl-World~\cite{guo2026ctrlworld} and Structured 4D~\cite{structured4d} leverage complementary observations for visual prediction and control. A separate line of work integrates visual prediction with learned action generation, including video-based control~\cite{du2023unipi,black2024susie,bu2024clover}, world-action models~\cite{zhu2025uwm,li2025uva,liao2025genie}, and predictive-representation policies~\cite{hu2025vpp}. Generalist robot policies~\cite{octo2024,liu2024rdt} also support multi-camera observations. We do not compare to these studies in our experiments as they differ from our focus on zero-shot planning through an action-conditioned latent world model.

Two concurrent works released on ArXiv on 09/2026 and 10/2026 are more directly related: DUET-DINO~\cite{duetdino} jointly predicts static and wrist-camera latents for zero-shot robotic planning, but reports approximately twice inference time for its dual-view models compared to corresponding single-view variants. RoboJEPA~\cite{zholus2026robojepa} supports single- and multi-view latent prediction and zero-shot planning, with a primary focus on scaling model capacity and computational resources to improve prediction and planning performance. These works demonstrate the effectiveness of multi-view latent planning. In contrast, our work is more efficiency-oriented and introduces a multi-view latent world model that reduces planning computation below the single-view V-JEPA-AC baseline while maintaining strong prediction accuracy and planning performance. We further investigate adaptive view reweighting to facilitate non-greedy, U-shaped manipulation trajectories without explicit subgoals.

%% file: sec/3_methodology.tex
\cutone
\section{Methodology}
\label{sec:method}
\cutone

We propose \modelname{}, a multi-view latent world model that achieves computational efficiency through a novel predictor architecture design, as illustrated in Figure~\ref{fig:method}. 

\cutone
\subsection{\modelname: efficient multi-view world model}
\cutone

Let $x_t^{(1)},x_t^{(2)},...,x_t^{(V)}$ denote the RGB observations from $V$ camera views at timestep $t$, $s_t\in\mathbb{R}^{7}$ denote the robot's end-effector state, and $a_t\in\mathbb{R}^{7}$ denote the action executed between timesteps $t$ and $t+1$. 
Like V-JEPA-AC~\cite{vjepa2}, \modelname{} operates in the representation space of a frozen V-JEPA encoder $E$. Each view is independently encoded as
$z_t^{(v)} = E(x_t^{(v)})\in\mathbb{R}^{N\times d}$,
where $N$ is the number of visual tokens per image and $d$ is the encoder feature dimension. We follow the original V-JEPA-AC implementation in which $256\times256$ RGB observations are encoded into 256 (i.e. $16\times16$) spatial tokens.

We introduce a computationally efficient predictor $P$ to model the temporal evolution of these latent representations. Like the original V-JEPA-AC predictor, $P$ consists of 24 block-causal ViT-L layers, with dense attention within each timestep and causal attention across timesteps. However, computational efficiency is achieved by processing only a small subset of tokens through most layers. Specifically, our predictor consists of three components: (1) a single-layer compressor $P_C$, which aggregates information from the visual tokens into a compact set of query tokens; (2) a 22-layer processor $P_p$, which processes only the query, state, and action tokens while the visual tokens bypass these layers; and (3) a single-layer decompressor $P_D$, which updates the bypassed visual tokens using the processed representations to produce the final predictions.

The detailed operation of $P$ is as follows: for each timestep $t$, the action $a_t$ and end-effector state $s_t$ are independently projected via linear layers $f_a$ and $f_s$ to $d$-dimensional embeddings and then concatenated with all visual tokens $z_t^{(1)}...z_t^{(V)}$ of the same timestep and a set of 64 trainable query tokens $Q\in \mathbb{R}^{64\times d}$ to form a combined representation $r_t \in \mathbb{R}^{(NV+66)\times d}$. Given an input of $T$ timesteps, we pass their combined representations through the compressor $P_C$ to obtain $r'_1...r'_T=P_C(r_1...r_T)$. Then, we separate each timestep's output $r'_t$ into two parts: $v_t\in\mathbb{R}^{NV\times d}$ which contains the outputs corresponding to the visual tokens, and $q_t\in\mathbb{R}^{66\times d}$ which contains the outputs corresponding to the state, action, and query tokens. Only $q_1...q_T$ are processed by $P_p$ and the majority of tokens ($v_1...v_T$) bypass these layers. We obtain $q'_1...q'_T=P_p(q_1...q_T)$. We concatenate $v_t$ and $q'_t$ for each timestep $t$, then pass them through the decompressor $P_D$ to obtain $\hat{r}_1,...\hat{r}_T=P_D((v_1,q'_1),...,(v_T,q'_T))$, where each $\hat{r}_t\in \mathbb{R}^{(NV+66)\times d}$. Finally, the predictions of future latent representation $\hat{z}_{t+1} \in \mathbb{R}^{NV \times d}$ can be obtained by extracting the outputs corresponding to the visual tokens in $\hat{r}_t$ for each $t\in[1...T]$, yielding predicted future representations for all camera views, i.e. $\hat{z}_{t+1}=(\hat{z}_{t+1}^{(1)}...\hat{z}_{t+1}^{(V)})$.

\cutone
\subsection{Training objective}
\label{sec:trainingobj}
\cutone

The training objective of \modelname{} is a multi-view adaptation of the training objective of V-JEPA-AC~\cite{vjepa2}. The visual encoder $E$ remains frozen, and only the efficient predictor $P$ is optimized. Given a sequence containing $T$ state transitions, the teacher-forcing objective is
$\mathcal{L}_{\mathrm{TF}}=\frac{1}{T}\sum_{t=1}^{T}\left|\hat{z}_{t+1}-z_{t+1}\right|_1=\frac{1}{T}\frac{1}{V}\sum_{t=1}^{T}\sum_{j=1}^{V}\left|\hat{z}_{t+1}^{(j)}-z_{t+1}^{(j)}\right|_1$, where $z_{t}=(z_{t}^{(1)}...z_t^{(V)})$ and $\hat{z}_{t}=(\hat{z}_{t}^{(1)}...\hat{z}_t^{(V)})$.

To improve autoregressive prediction, we additionally apply a rollout objective in which predicted representations are recursively fed back into the predictor to perform a K-step autoregressive rollout: we first define $\hat{z}_1^{AR}=z_1$, then recursively predict 
$\hat{z}_{t+1}^{AR}=P\left(f_a(a_1)...f_a(a_t),f_s(s_1)...f_s(s_t),\hat{z}_1^{AR}...\hat{z}_t^{AR}\right)$
and compute the loss $\mathcal{L}_{\mathrm{AR}}=\frac{1}{K}\sum_{t=2}^{K+1}|\hat{z}_t^{AR}-z_t|_1$. The overall training loss is the sum of the two losses: 
$\mathcal{L}=\mathcal{L}_{\mathrm{TF}}+\mathcal{L}_{\mathrm{AR}}$.

\cutone
\subsection{Zero-shot planning}
\cutone

We perform zero-shot goal-conditioned planning by optimizing candidate action sequences in the learned latent space. Given the current observations $\{x_t^{(j)}|j\in[1..V]\}$ and goal observations $\{x_g^{(j)}|j\in[1..V]\}$, we encode them with the frozen visual encoder and autoregressively roll out the world model under a candidate action sequence $\hat{a}$ to obtain the predicted future representations $\{\hat{z}_{t+H}^{(j)}|j\in[1..V]\}$. We define the planning energy as the sum of latent $L_1$ distances to the goal across the three views:
$\mathcal{E}(\hat{a})=\sum_{j=1}^{V}\left|\hat{z}_{t+H}^{(j)}-z_g^{(j)}\right|_1$, where $z_g^{(j)}=E(x_g^{(j)})$ is the encoded latents of the goal.
Following V-JEPA-AC~\cite{vjepa2}, we use the Cross-Entropy Method (CEM)~\cite{rubinstein1997optimization} to approximately minimize this energy over candidate action sequences, execute only the first action of the optimized sequence, and then replan from the new observation.

%% file: sec/4_experiments.tex
\cutone
\section{Experiments}
\label{sec:exp}
\cutone

We comprehensively evaluate \modelname{} in the following experiments: (1) one-step action prediction on DROID validation set to quantitatively assess planning accuracy under controlled conditions; (2) simulated robotic manipulation to evaluate task success across hundreds of randomly generated scenes; and (3) real-world robotic manipulation to assess practical planning performance. For each planning step, all evaluated models use 10 CEM iterations with 300 sampled candidate actions per iteration. Across all experiments, we use only the current frame from each camera as context and a planning horizon of one action, following~\cite{vjepa2}. We empirically found that additional context frames provide no noticeable performance improvement while substantially increasing planning computation.

\cutone
\subsection{Model implementation and training}
\cutone

To ensure fair comparisons, all compared predictor models are trained on the same training split of DROID dataset~\cite{droid} and use the same frozen V-JEPA-2.1 ViT-L~\cite{vjepa21} encoder, allowing us to isolate the effects of predictor architecture. We only use the encoder's final layer output as visual representation tokens.  We train each predictor model for 300 epochs, evaluate validation loss every 50 epochs and select the checkpoint with the lowest validation loss. Full implementation and training details are provided in Appendix~\ref{app:trainingdetails}.

\begin{figure*}
    \centering
    \includegraphics[width=1\linewidth]{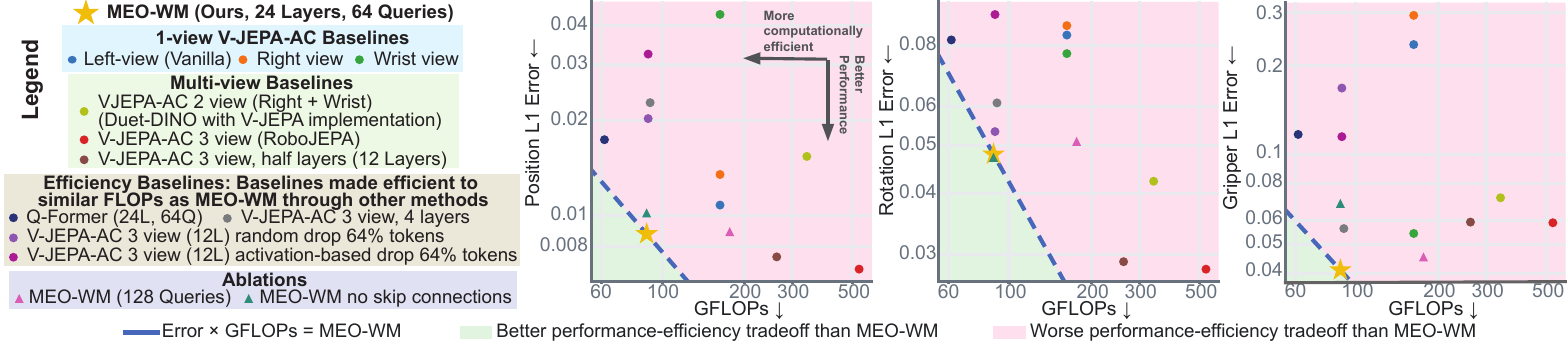}
    \cuttwo
    \cuttwo
    \cuttwo
    \caption{Results of the one-step action prediction experiment on trajectories from the DROID validation split~\cite{droid}. We evaluate \modelname{} against 1-view V-JEPA-AC~\cite{vjepa2} baselines, multi-view baselines~\cite{duetdino,zholus2026robojepa}, efficiency baselines~\cite{li2023blip2}, and ablations. Each model predicts the action given the start and target frames exactly one action apart. We measure L1 error on position, rotation and gripper states of the action, and plot them against each model's compute on a single predictor forward pass. \modelname{} (gold star) achieves the best performance–efficiency trade-off, measured by the product of error and FLOPs, across all three action components except for one ablation in rotation prediction. The green and red regions indicate more and less favorable trade-offs relative to \modelname{}, respectively.}
    \cuttwo
    \cutone
    \label{fig:exp1}
\end{figure*}

\cutone
\subsection{One-step action prediction}
\cutone

To quantitatively evaluate each zero-shot planning model's ability to generate accurate robotic actions, we randomly sample 100 trajectories from the validation split of DROID dataset~\cite{droid}, and select a pair of timesteps separated by 0.25s (the standard time interval for one action step in DROID~\cite{droid} dataset). We use the camera views from the first timestep as the current observation and the views from the second timestep as the target, and use zero-shot planning models to plan for 1 step. We compute the mean L1 error between the planned action and the ground-truth action derived from robot state annotations, separately for position, rotation, and gripper state. We plot these errors against the computation of a single predictor forward pass in FLOPs. Full experiment procedure is available in Appendix~\ref{app:onestepproc}. 

We comprehensively compare our approach, \modelname, against single-view V-JEPA-AC baselines~\cite{vjepa2} using each of the 3 views, multi-view V-JEPA-based baselines adapted from Duet-DINO~\cite{duetdino} (2-view) and RoboJEPA~\cite{zholus2026robojepa} (3-view), efficiency baselines that improve the efficiency of three-view models through alternative methods (Q-Former~\cite{li2023blip2}, random or activation-based token dropping, layer reduction), and architectural ablations of \modelname{} (no skip connections, more query tokens). Detailed descriptions of baselines and ablations are available in Appendix~\ref{app:onestepbaseline}. We show the results in Figure~\ref{fig:exp1}. \modelname~achieves the best overall performance-efficiency tradeoff, as it has the lowest product of error and FLOPs (a common form of metric in accuracy-compute tradeoff  studies~\cite{brigato2026nochampions,he2018amc}) across 3 charts with the exception of one ablation in the rotation chart. Full numerical results and additional wall clock time analysis is available in Appendix~\ref{app:clock}.

\cutone
\subsection{Simulated Experiments}
\cutone

\begin{figure}
    \centering
    \includegraphics[width=1.01\linewidth]{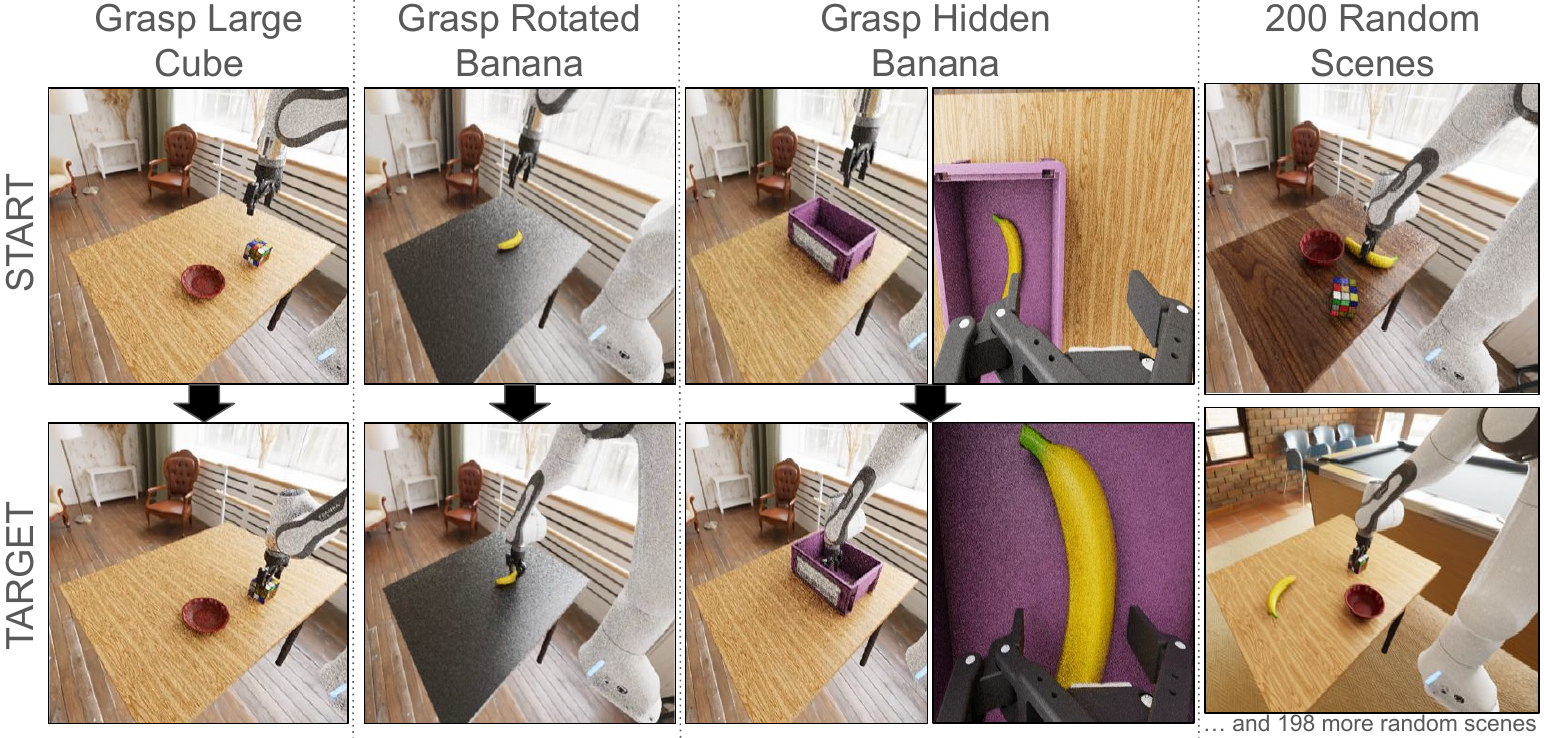}
    \cuttwo
    \cuttwo
    \cuttwo
    \cutone
    \caption{Illustration of simulated experiments: each of the first 3 tasks have fixed setup each repeated 10 times; in addition, we generate 200 random scenes with different backgrounds and objects to thoroughly evaluate the planning methods.}
    \label{fig:42illus}
    \cutone
\end{figure}

We comprehensively evaluate \modelname~against 1-view V-JEPA-AC baseline in a simulated environment  built on the Sim-Evals project~\cite{jain_sim_evals} that adapts IsaacSim~\cite{mittal2025isaaclab} to reproduce the robot arm, gripper, and three-camera setup used in DROID~\cite{droid}. We first evaluate the models' success rates on 3 grasping tasks in fixed scenes: (1) grasping large cube, which tests the model's capabilities to accurately perceive and plan with the gripper's 3D position; (2) grasping rotated banana, which requires the robot arm to rotate its gripper sideways to grip the banana and thus tests the model's 3D gripper rotation control; (3) grasping hidden banana, where the target object is hidden from the left view and thus tests the models' planning capabilities when some views are obstructed. Target views are generated by positioning the gripper around the target object using manually specified action sequences. Each task was repeated 10 episodes with different random seeds. Each episode runs for a fixed number of planning steps, after which the gripper automatically closes and lifts. An episode is considered successful if the target object is lifted by this scripted close-and-lift operation. In addition, we generated 200 random tasks (random scene background, table texture, target object placements, and irrelevant objects). Details of the random scene generation process are available in Appendix~\ref{app:200scenes}. We evaluate each model for 1 episode per randomly generated task, and success is automatically determined by the same close-and-lift protocol. Illustrations of simulated tasks are available in Figure~\ref{fig:42illus}, and the results are in Table~\ref{tab:simulated}. \modelname~outperforms V-JEPA-AC baseline by large margins across all tasks while using less overall compute. These results demonstrate more reliable position and rotation control, as well as greater robustness to partial visual occlusion. Additional experiment details and planned trajectory examples are available in Appendix~\ref{app:simulated}.

\begin{table}[]
\centering
\footnotesize
\begin{tabular}{ll|cc}
\toprule
Task & Requirement & V-JEPA-AC & \modelname{} \\ \hline
Grasp large cube & Precise gripper position control & 70\% & \textbf{100\%} \\ \hline
Grasp rotated banana & Precise gripper position and rotation control & 0\% & \textbf{80\%} \\ \hline
Grasp hidden banana & \begin{tabular}[c]{@{}l@{}}Precise gripper position control with\\ object blocked from left view\end{tabular} & 0\% & \textbf{100\%} \\ \hline
\begin{tabular}[c]{@{}l@{}}Grasp different objects from 200\\ randomly generated scenes\end{tabular} & Precise gripper position and rotation control & 13\%  & \textbf{61.5\%} \\ \bottomrule
\end{tabular}
\cuttwo
\caption{Results of experiments in simulated environment. We compare \modelname{} against the 1-view V-JEPA-AC baseline on 3 fixed grasping tasks (10 trials each) and 200 randomly generated scenes with different objects and backgrounds. \modelname{} substantially outperforms V-JEPA-AC across all tasks, demonstrating more accurate and robust zero-shot robotic planning.}
\label{tab:simulated}
\end{table}

\begin{figure}
    \centering
    \includegraphics[width=\linewidth]{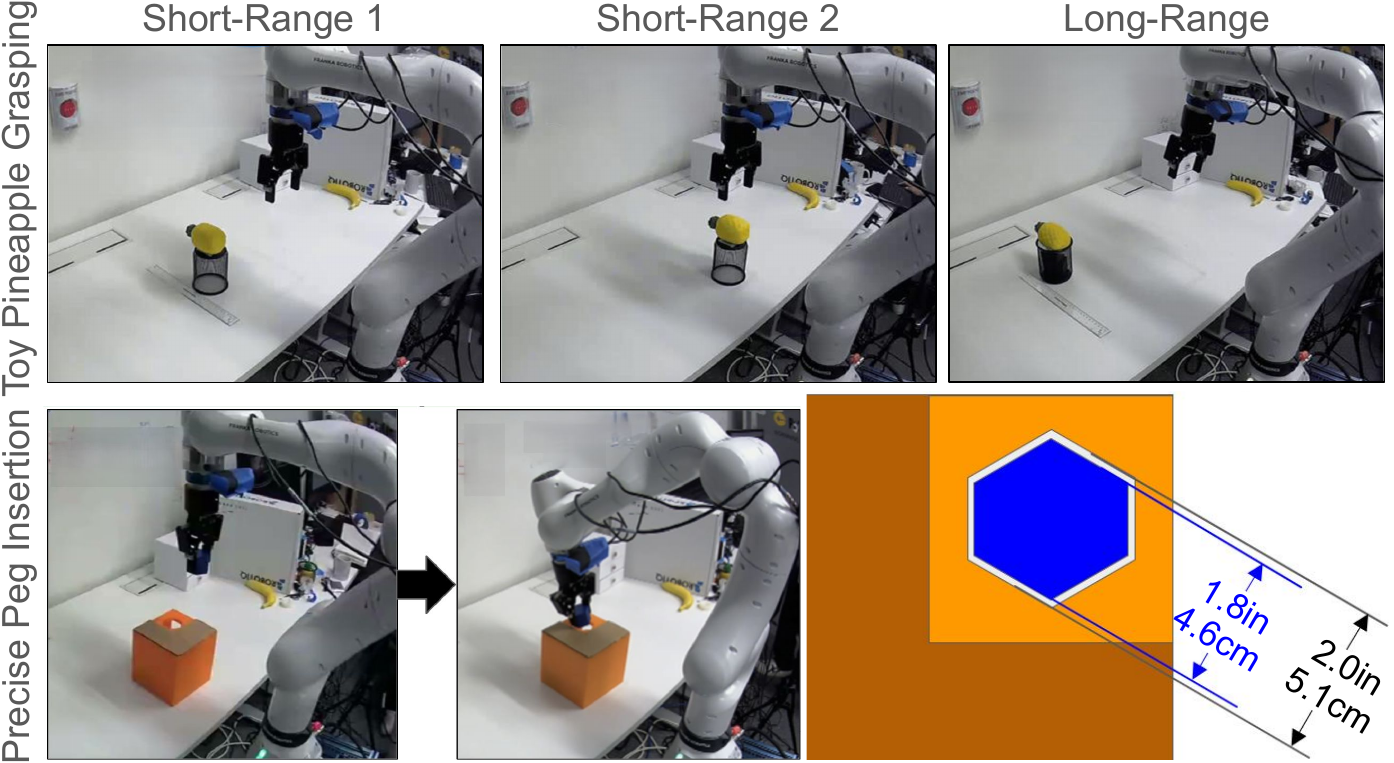}
    \cuttwo
    \cuttwo
    \cuttwo
    \caption{Illustration of real world experiments: we first illustrate the 3 different settings in toy pineapple grasping: short-range 1, where the toy is close to the initial gripper location; short-range 2, where the pineapple appears to be directly below the gripper but is actually farther behind (thus confusing through 1 view); and the long-range setting. In addition, we include a very challenging hexagonal peg insertion task through a very tight hole.}
    \label{fig:43illus}
\end{figure}

\begin{table}[]
\centering
\footnotesize
\begin{tabular}{ll|cc}
\toprule
Task & Requirement & V-JEPA-AC & \modelname{} \\ \hline
Easy short-range toy pineapple grasp & Precise gripper position control & \textbf{100\%} & \textbf{100\%} \\\hline
Depth-aligned toy pineapple grasp & \begin{tabular}[c]{@{}l@{}}Precise 3D depth perception and\\ gripper position control\end{tabular} & 0\% & \textbf{100\%} \\ \hline
Long-range toy pineapple grasp & \begin{tabular}[c]{@{}l@{}}Precise gripper position control and\\ planning towards far-away target\end{tabular} & 10\% & \textbf{70\%} \\\hline
Peg Insertion through very tight hole & \begin{tabular}[c]{@{}l@{}}Extremely precise gripper position control\\ and fine-grained action planning\end{tabular} & 0\% & \textbf{80\%}\\ \bottomrule
\end{tabular}
\cuttwo
\caption{Results of real-world robotic manipulation experiments. We compare \modelname{} against 1-view V-JEPA-AC baseline on 3 toy pineapple grasping tasks with varying levels of difficulty and a challenging peg insertion task requiring extremely precise gripper control. \modelname{} substantially outperforms V-JEPA-AC on all challenging tasks, demonstrating more accurate and reliable zero-shot robotic manipulation in real-world environments.}
\label{tab:realrobot}
\cuttwo
\end{table}

\cutone
\subsection{Real Robot Experiments}
\cutone

We evaluate \modelname~against 1-view V-JEPA-AC baseline on a real-world Franka robot arm equipped with a Robotiq gripper, using the same three-camera setup as in DROID~\cite{droid}. For each task, we obtain the target views by manually operating the robotic arm to complete the task and capture the views. Then, the planning model repeatedly executes the observe-plan-act loop until either the task is completed or maximum step limit is reached. We first evaluate both planning models on toy pineapple grasping with several different setups: (1) short-range 1: the toy pineapple is close to the initial gripper location, and both planning models achieve 100\% success rates; (2) short-range 2: From the left camera, this configuration makes the pineapple appear aligned with the gripper despite a substantial difference in depth, making accurate position estimation from a single view challenging. The single-view baseline fails to complete this task, whereas \modelname{} achieves a 100\% success rate. (3) long-range: the toy pineapple is placed farther from the initial gripper position, requiring more consecutive planning steps to reach. \modelname{} demonstrates greater reliability over longer manipulation trajectories, achieving a 70\% success rate compared with 10\% for V-JEPA-AC. All setups are illustrated in Figure~\ref{fig:43illus}.

We additionally evaluate both models on a challenging hexagonal peg insertion task. As illustrated in Figure~\ref{fig:43illus}, the gripper must insert a hexagonal peg through a matching hole that is only a few millimeters wider than the peg. An episode is considered successful only if the peg passes completely through the hole without becoming stuck, requiring extremely precise perception and action control. V-JEPA-AC fails in all trials, whereas \modelname{} achieves an 80\% success rate, demonstrating substantially improved performance on fine-grained manipulation tasks.

Additional real robot experiment details and planned trajectory examples are available in Appendix~\ref{app:real}.

\cutone
\subsection{Compressor Attention Visualization}
\cutone

\begin{figure}
    \centering
    \includegraphics[width=\linewidth]{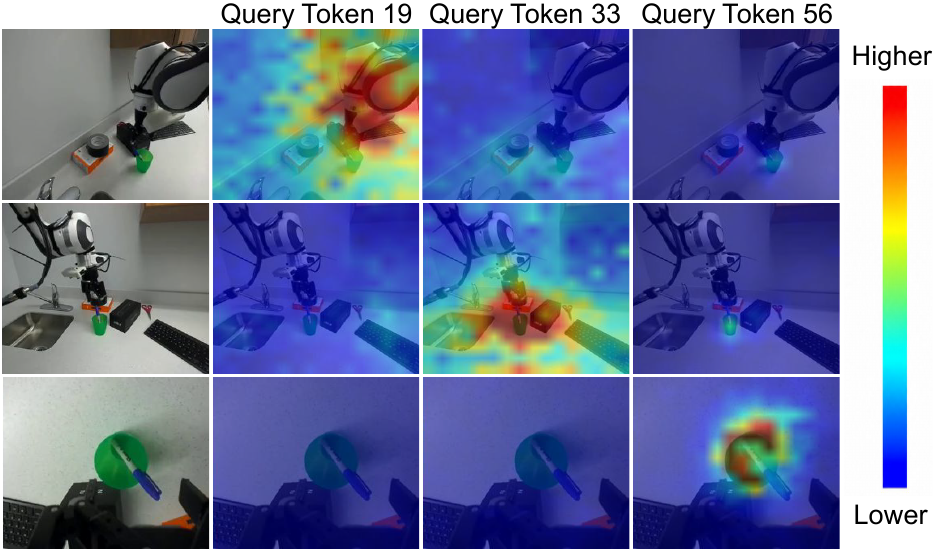}
    \cuttwo
    \cuttwo
    \cuttwo
    \caption{Attention visualization of the compressor layer from example query tokens over visual tokens from all 3 camera views. Each query token attends to different parts of the views. }
    \label{fig:attention}
    \cuttwo
    \cutone
\end{figure}

We qualitatively visualize \modelname{}'s compressor attention maps showing attention from query tokens to visual tokens. We found that the trainable query tokens each attend to different aspects of the 3 views. As shown in the example in Figure~\ref{fig:attention}, query token 19 focuses on the robot arm in the left view, query token 33 focuses on the gripper and objects beneath the gripper in the right view, and query token 56 focuses on the items immediately under the gripper, primarily attending to the wrist view while also slightly highlighting the same items in the other two views. Additional analysis (with details and examples shown in Appendix~\ref{app:attention}) indicates that aggregated attention across the 64 query tokens has good coverage over all non-empty locations over all 3 views, and that some query tokens attend to specific semantic information (e.g. objects beneath gripper, tabletop, etc) rather than fixed spatial position in a view. These attention patterns suggest that the query tokens aggregate meaningful visual information.

%% file: sec/5_dvw.tex
\cutone
\section{View Reweighting for U-shaped Tasks}

\cutone

\subsection{Problem Statement}
\cutone

\begin{figure*}
    \centering
    \includegraphics[width=\linewidth]{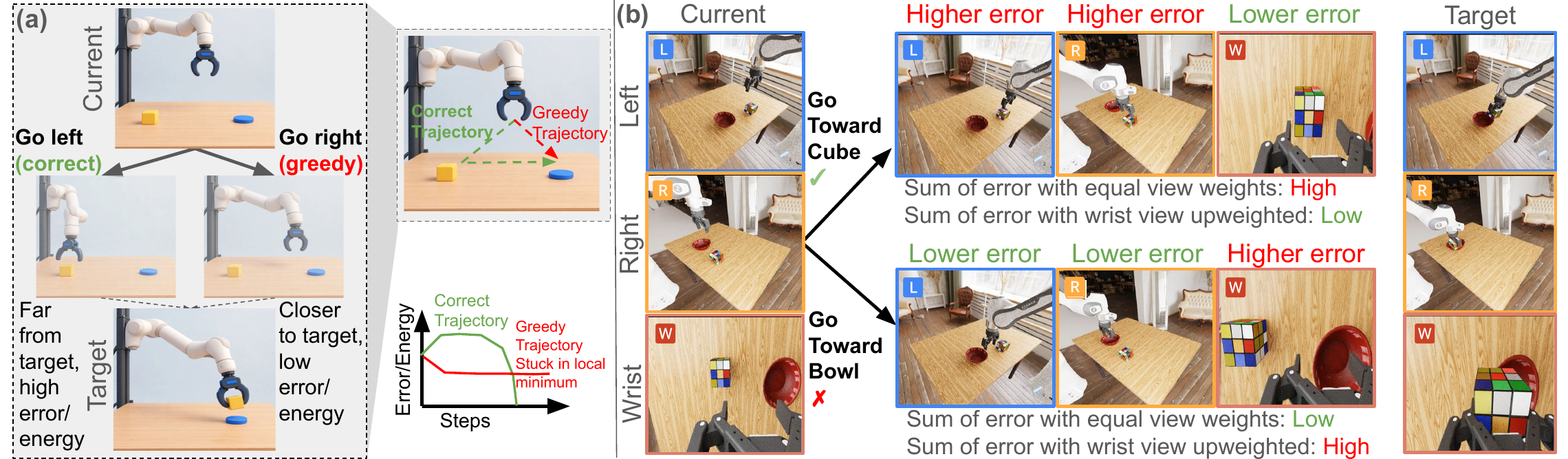}
    \cuttwo
    \cutone
    \caption{\textbf{(a)} The challenge of U-shaped tasks: successful manipulation often requires intermediate actions that temporarily increase the distance to the final goal, causing greedy planners to favor incorrect actions. \textbf{(b)} Different actions affect the goal-matching errors of individual camera views differently. By dynamically adjusting their relative contributions to the planning energy, Dynamic View Weighting (DVW) enables the planner to favor task-progressing actions that would otherwise be disfavored by the unweighted objective.}
    \label{fig:dvw}
    \cuttwo
    \cuttwo
\end{figure*}

A major known challenge of zero-shot robotics planning through world models is completing tasks that require non-greedy planning~\cite{vjepa2,zhang2026hierarchical,zholus2026robojepa}. For example, pick-and-place tasks often require the robot to first approach and grasp an object before moving it toward the final goal. As illustrated in Figure~\ref{fig:dvw}(a), the intermediate actions may temporarily increase the latent distance (i.e. planning error/energy) to the final goal, even though they are necessary for successful task completion. We refer to such tasks as “U-shaped” tasks. Simple greedy planning often fails in these settings because it favors actions that immediately reduce the goal-matching energy rather than actions that facilitate eventual task completion. Prior works have tackled this challenge through several methods: (1) providing subgoal target views such that the model only needs to plan simple trajectories towards the subgoals, but this approach requires manually specified subgoals; (2) multi-step rollouts~\cite{vjepa2,vjepa21}: rolling out the trajectory for multiple actions with the predictor theoretically allows  CEM to find the correct non-greedy next action in U-shaped tasks, but this approach rarely works in practice due to exponential increase of CEM search space and severe compounding error in multi-step predictor rollouts~\cite{vjepa2}; (3) hierarchical world model~\cite{zhang2026hierarchical} addresses this challenge by introducing a higher-level model that predicts intermediate subgoal representations and a lower-level model that plans toward these subgoals. Although this approach improves planning performance relative to multi-step rollouts, it introduces additional architectural complexity and computational cost relative to one-step planning. In contrast, we introduce Dynamic View Weighting (DVW), a lightweight approach that facilitates zero-shot planning of U-shaped tasks while retaining the computational efficiency of one-step planning.

\begin{algorithm}[t]
\caption{\modelname+DVW}
\label{alg:dvw}
\footnotesize
\begin{algorithmic}[1]
    \State Given target views $x_g^{(1)},x_g^{(2)},x_g^{(3)}$, V-JEPA Encoder $E$, \modelname{} predictor $P_{3view}$, Decision-tree-based DVW classifier $C$
    \State stick\_turns=0; current\_upweight=False
    \For{t=0,1,...,T:}
        \State $x_t^{(1)},x_t^{(2)},x_t^{(3)}$=Obtain\_current\_camera\_views()
        \State $s_t$=Obtain\_current\_robot\_state()
        \If{stick\_turns $>$ 0}
            \State stick\_turns -= 1 \textcolor{green}{\# Stick to existing weighting}
        \Else
            \State upweight = $C(x_t^{(1)},x_t^{(2)},x_t^{(3)},s_t,x_g^{(1)},x_g^{(2)},x_g^{(3)})$
            \If{upweight != current\_upweight}
                \State stick\_turns = 5 \textcolor{green}{\# stick to new weight}
            \EndIf
            \State current\_upweight = upweight
        \EndIf
        \State $w_t^{(1)},w_t^{(2)},w_t^{(3)}$ = (1,1,5) if current\_upweight else (1,1,1)
        \State Perform CEM planning to obtain $\hat{a}_t$ with view-weighted energy
        \State Execute $\hat{a}_t$ on robot
    \EndFor
\end{algorithmic}
\end{algorithm}

\begin{figure}
    \centering
    \includegraphics[width=1.01\linewidth]{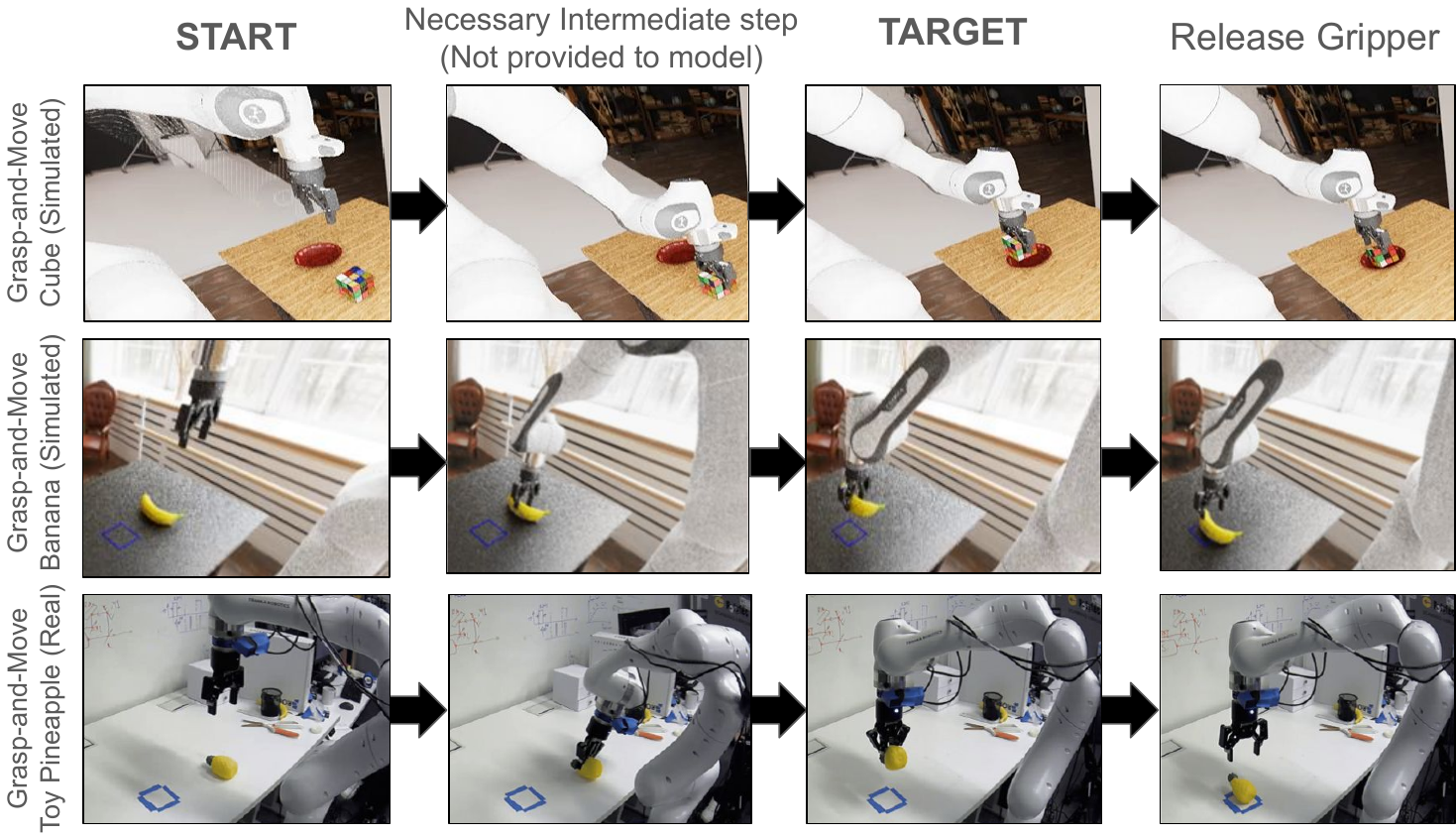}
    \cuttwo
    \cuttwo
    \cuttwo
    \caption{Illustrations of the 3 U-shaped tasks evaluated. We provide the target state views to the planning models with no subgoals. Gripper is programmed to release at the end. Task success is judged by whether the object falls onto the bowl/square.}
    \label{fig:dvwexp}
    \cuttwo
    \cutone
\end{figure}

\cutone
\subsection{Dynamic View Weighting (DVW)}
\label{sec:dvwdesc}
\cutone

We observed that in common U-shaped tasks, each view's error (i.e. the latent distance to the goal) can change differently across views following an action. As illustrated in Figure~\ref{fig:dvw}(b), when we need to first grasp an object and then move it to another location, if we initially move towards the object (correct action), the left/right view error will likely increase as the robotic arm moves farther from the target state, but the wrist view error may decrease as the gripper gets closer to the object; if we move directly towards the target robot arm pose (greedy), the left/right view error will likely decrease, but wrist view error may increase as the gripper gets farther from the object. Therefore, if we run \modelname{} with 1-step rollout, it will select between greedy and correct actions depending on the relative changes in view-specific errors, but it often results in greedy behavior or oscillation between the object and target. %

Therefore, we can influence \modelname{}'s choice of action by dynamically reweighting the errors from each view: $\mathcal{E}_t(\hat{a})=\sum_{j=1}^{3}w^{(j)}_t\left|\hat{z}_{t+H}^{(j)}-z_g^{(j)}\right|_1$, where $w_t^{(j)}$ are view weights that are dynamically assigned at each timestep. Setting the 3 view weights to (1,1,1) is equivalent to unweighted \modelname. In U-shaped tasks, however, we can dynamically first assign higher weights to the wrist-view camera so that the planned actions are less dominated by left/right views and thus less greedy, and then restore equal weights to allow simple greedy planning once we are past the "bottom of the U". 
To perform dynamic weight assignment, we trained a simple decision-tree-based classifier to determine whether to upweight wrist view by 5$\times$ or keep equal weights across all views before each action planning. The classifier is trained exclusively on trajectories from the DROID training split, using labels derived from action prediction accuracy rather than downstream task-specific annotations. Consequently, DVW requires no task-specific training or adaptation for the evaluated manipulation tasks, preserving the zero-shot planning setting. Full details of classifier training are in Appendix~\ref{app:dvwrf}. To improve trajectory consistency and prevent rapid oscillations between weighting configurations, we retain each newly selected configuration for a fixed number of subsequent planning steps before allowing another change. We call this approach \textbf{\modelname+DVW} (Alg~\ref{alg:dvw}). Although the planner still performs one-step optimization, dynamically adjusting the view weights enables non-greedy behavior.

\begin{table}[]
\centering
\footnotesize
\begin{tabular}{lc|ccc}
\toprule
Task & Environment & V-JEPA-AC & \modelname{} & \modelname+DVW \\ \hline
Grasp cube and move to target & Simulated (IsaacSim) & 0\% & 20\% & \textbf{60\%} \\ \hline
Grasp banana and move to target & Simulated (IsaacSim) & 0\% & 0\% & \textbf{80\%} \\ \hline
Grasp toy pineapple and move to target & Real-World & 0\% & 0\% & \textbf{70\%}\\
\bottomrule
\end{tabular}
\cuttwo
\caption{Results on U-shaped task experiments. Through dynamic view weighting, \modelname+DVW was able to plan through these challenging tasks zero-shot with high success rates.}
\label{tab:dvw}
\cuttwo
\end{table}

\cutone
\subsection{Experiments}
\cutone

We evaluate \modelname{} and \modelname+DVW against 1-view V-JEPA-AC baseline on several grasp-and-move U-shaped tasks, both in simulated enviroment and on a real-world robot arm. Only final goal observation is provided,  with no subgoals. We illustrate the 3 tasks in Figure~\ref{fig:dvwexp}, and the results are shown in Table~\ref{tab:dvw}. 1-view V-JEPA-AC baseline failed to complete any of these U-shaped tasks, while \modelname{} achieves a 20\% success rate on the cube task; \modelname+DVW was able to complete all three tasks with significantly higher success rate, which shows that DVW enables \modelname{} to have a better chance at solving U-shaped tasks. Additional experiment details and full-trajectory examples are in Appendix~\ref{app:dvwexp}.

%% file: sec/6_conclusions.tex
\cutone
\section{Conclusions}
\cutone

We present \modelname{}, an efficient multi-view latent world model that substantially reduces computational cost while maintaining strong performance. By jointly modeling three camera views through a token-efficient predictor, \modelname{} achieves approximately 6$\times$ fewer predictor FLOPs than a naive three-view extension and even lower planning latency than the original single-view V-JEPA-AC baseline. Extensive simulated and real-world experiments demonstrate substantial improvements in task success, three-dimensional manipulation accuracy, and robustness to visual occlusion. Furthermore, we introduce Dynamic View Weighting, a lightweight approach that enables non-greedy, U-shaped manipulation trajectories without explicit intermediate subgoals or additional hierarchical world models. Our findings demonstrate that incorporating richer multi-view observations need not increase computational cost when paired with an appropriately designed predictive architecture, and that multi-view representations provide additional flexibility for goal-conditioned planning.

%% file: sec/X_suppl.tex
\clearpage
\setcounter{page}{1}
\maketitlesupplementary

\renewcommand{\thesection}{\Alph{section}}
\setcounter{section}{0} 

\section{Dataset, Model and Training Details}
\label{app:trainingdetails}

\subsection{Dataset}

We train and validate our world model on DROID (Distributed
Robot Interaction Dataset)~\cite{droid}, a large-scale
real-world robotic manipulation dataset comprising approximately
76K demonstration trajectories and 350 hours of robot interaction
data, collected across 564 scenes and 86 tasks in 52 buildings.
All trajectories are collected through human teleoperation of
Franka Emika Panda robot arms equipped with Robotiq 2F-85
grippers. Each trajectory contains three temporally synchronized
RGB camera streams (two external ZED 2 cameras and one
wrist-mounted ZED Mini camera), along with corresponding robot
states and control commands, recorded at 15 Hz.
The diversity of environments, objects, manipulation tasks,
and camera perspectives makes DROID particularly suitable for
learning generalizable multi-view latent dynamics.

We represent the robot state at each timestep as a
7-dimensional vector $\mathbf{s}_t \in \mathbb{R}^7$,
consisting of a 6-dimensional end-effector pose and a scalar
gripper state. The first three dimensions represent the
Cartesian position $(x,y,z)$ of the end-effector in meters
relative to the robot base frame, while the next three
dimensions represent its orientation using Euler angles
(roll, pitch, and yaw) in radians. The last dimension
represents the normalized gripper closure, ranging from
0 (fully open) to 1 (fully closed), with intermediate
values corresponding to partial closure. Rather than directly
using the recorded control commands, we derive the action
between two temporally adjacent sampled frames as the
difference between their corresponding 7-dimensional robot states.
The resulting 7-dimensional action vector describes the
changes in end-effector position, orientation parameterization,
and gripper closure between the two observations.

We randomly partition the dataset at the trajectory level,
using 95\% of the trajectories for training and the remaining
5\% for validation (approximately 72.2K and 3.8K trajectories,
respectively). This ensures that observations from the same
trajectory do not appear in both splits. During training, we randomly sample a 1.75-second interval from each trajectory and take frames 0.25s apart as each timestep (8 timesteps total). We do not use any trajectories that are shorter than 1.75 seconds during training. We only use the 3 camera views provided in the dataset for each timestep (left view, right view, wrist view). The ``extrinsics'' part of the dataset is not used. Each camera view (1280x720 in native resolution) is first center-cropped to 960x720, then resized to 256x256, following the original V-JEPA-AC setup~\cite{vjepa2}. 

\subsection{Model implementation and training hyperparameters}

For all experiments and evaluations in this paper, our method \modelname{} was implemented as follows: the encoder $E$ was a pre-trained ViT-L V-JEPA 2.1 target encoder~\cite{vjepa21} trained for 256x256 inputs. For efficiency, we only use the final-layer output of the V-JEPA 2.1 encoder as visual representations instead of concatenating intermediate layer outputs. Although V-JEPA 2.1 encoders typically take in 2 frames at once (each visual token is thus a 2x3x16x16 tubelet), we follow V-JEPA-AC implementations \cite{vjepa2,vjepa21} to simply duplicate each robotic input frame to fill the tubelets. Therefore, there are 768 input visual tokens per timestep (3 camera views, 256 visual tokens from each camera view).

The \modelname{} efficient predictor is based on a 24-layer ViT-L transformer model with hidden dimension 1024 (16 heads) and no CLS token. The model contains an additional set of 64 trainable query tokens (1024-dim each). The first layer is the compressor layer, the middle 22 layers are the processor layers, and the last layer is the decompressor layer (see section~\ref{sec:method}). All layers are temporally block-causal, meaning that when a sequence of visual tokens and state/action tokens from multiple timesteps are passed in, for each layer, the tokens used for that layer (i.e. all tokens for compressor/decompressor layers, only query+state+action tokens for processor layers) can attend to all other tokens used in the layer that belong to the same timestep or an earlier timestep.

We train the model using the sum of the teacher-forcing loss and the autoregressive loss, which we have described in detail in Section~\ref{sec:trainingobj}. Both losses are implemented as mean L1 loss objectives between the predicted future representations of visual tokens from all camera views and the encoded representation of the ground truth visual tokens. The encoder is frozen throughout the training process, and only the efficient predictor and trainable query tokens are trained. We train for 300 total epochs (with 300 steps per epoch) and perform validation every 50 epochs, selecting the checkpoint with the lowest validation loss as our final checkpoint. We use the Adam optimizer with a maximum learning rate of 1e-4, with an initial learning rate of 1e-5 that warms up to the maximum learning rate over the first 15 epochs and a learning-rate annealing schedule starting at epoch 215 which linearly decreases the learning rate until it reaches 0 at the end of epoch 315 (but we only train to epoch 300). We use a weight decay of 0.002. To improve training stability, we perform gradient clipping (to 1.0 Grad-Norm) starting from epoch 25. We train on 4 nodes with 8 H200 GPUs each, with batch size 16 on each GPU (512 total batch size across all GPUs).

\section{Query token attention visualization}
\label{app:attention}

\begin{figure*}
    \centering
    \includegraphics[width=1.07\linewidth]{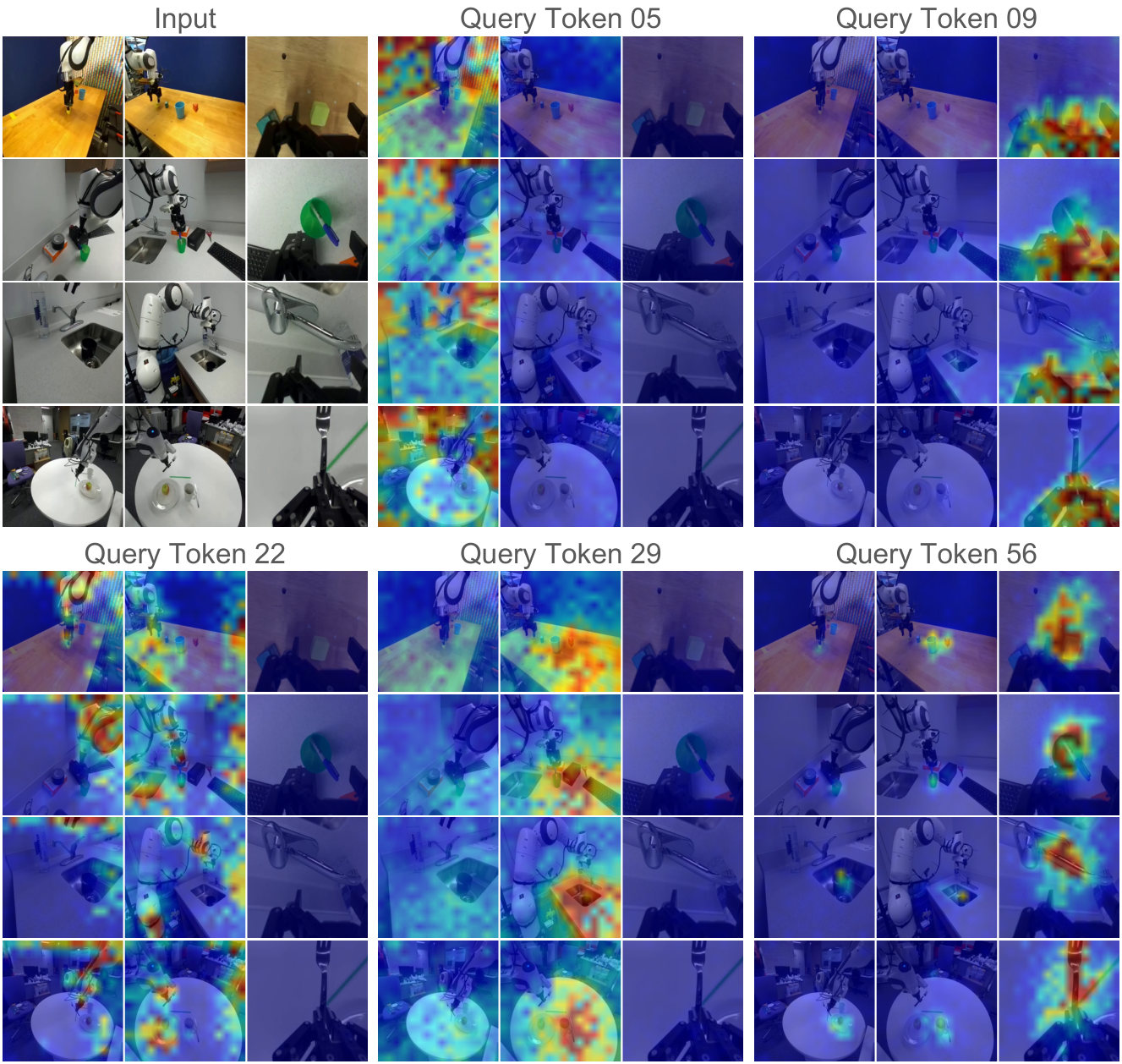}
    \caption{We show attention visualizations of the compressor layer from 5 query tokens to visual tokens from all 3 views over 4 different inputs from different trajectories from the validation split of the DROID~\cite{droid} dataset. Each query token clearly focuses on a specific concept/region combination: Query 05 focuses on the background patches of the left view (low attention on the robot arm and objects); Query 09 focuses on the gripper from the wrist view; Query 22 focuses on the robot arm from left/right view and also objects from the right view; Query 29 focuses on the tabletop from the right view; and Query 56 focuses on the object directly below the gripper (most attention in wrist view, but also some attention on left/right view on the same object). These examples suggest that each query is trained to attend to specific regions and/or semantic concepts, and do not always attend to the patches in the exact same spatial location.}
    \label{suppfig:attn_pick}
\end{figure*}

\begin{figure*}
    \centering
    \includegraphics[width=\linewidth]{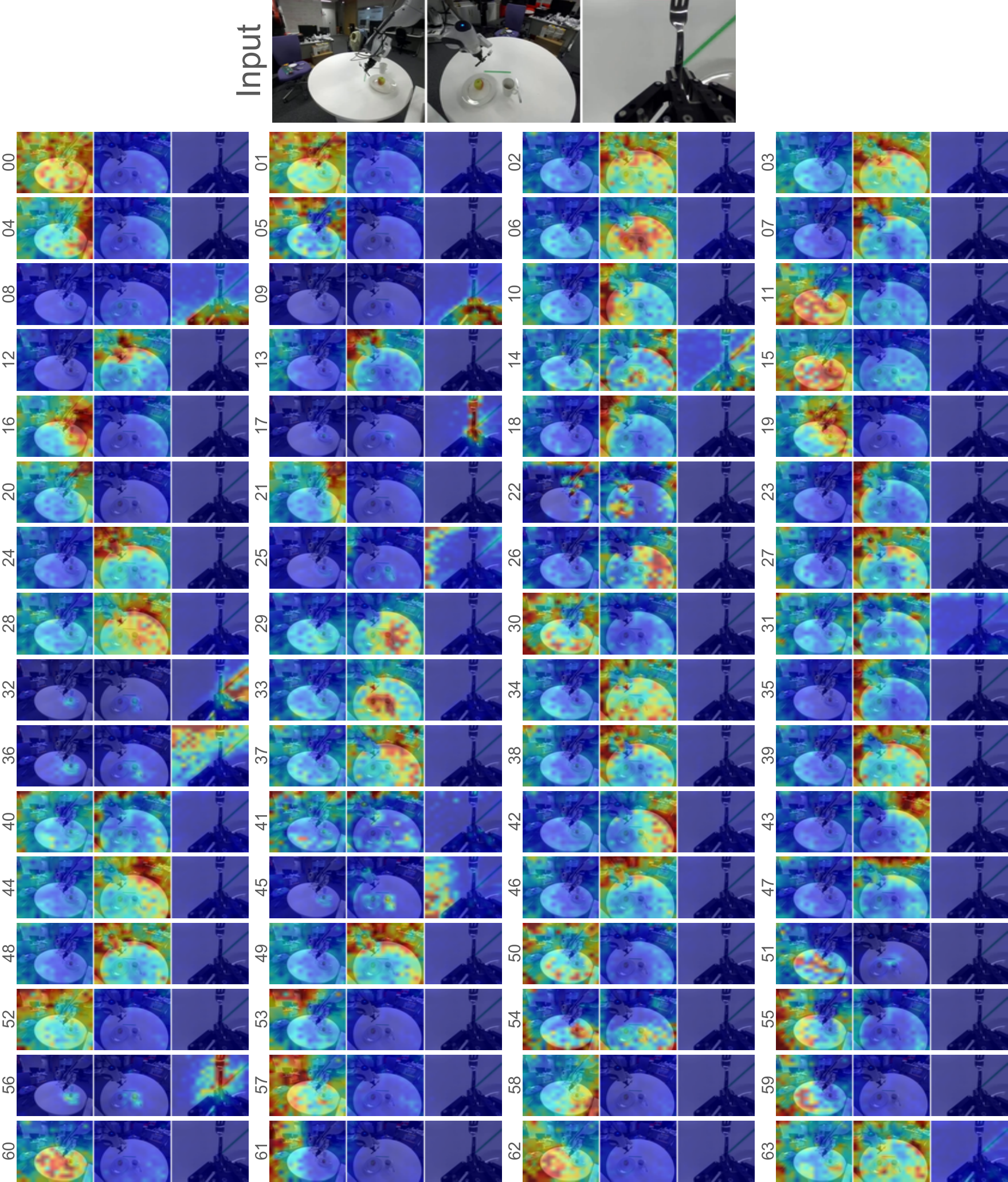}
    \caption{We show attention visualizations of all 64 query tokens from the same input (from the DROID~\cite{droid} dataset validation split) from the compressor layer over the visual tokens of all 3 views. We can see that all regions and most relevant semantic items are covered by attention from one or more queries. We also noticed that the patches on the top/left edges of images are covered a lot, which may be due to the V-JEPA encoder's tendency to encode certain global semantic information in edge patch embeddings.}
    \label{suppfig:attn64}
\end{figure*}

We present additional attention visualizations of the compressor layer (from the trainable query tokens over the visual tokens) over input frames from the DROID~\cite{droid} dataset to show that (1) as shown in Figure~\ref{suppfig:attn_pick} each query token is learned to encode specific regions or concepts from one or more views, and their attention pattern often follows the semantic content of the views rather than simply attending to the same spatial locations across different inputs; (2) we show an attention visualization of all 64 query tokens from one input timestep in Figure~\ref{suppfig:attn64}, and we can see that the queries' attention overall covers almost all regions and patches among the 3 camera views. This indicates that the compressor layer and query tokens are well-trained and are able to extract relevant information from all 3 views that needs to be processed by the processor, thus explaining how \modelname{} was able to maintain strong prediction accuracy while only 66 tokens are being computed through the majority of its layers.

\section{DVW Classifier Training Details}
\label{app:dvwrf}

We provide additional details on the training and inference procedure of the Dynamic View Weighting (DVW) classifier introduced in Section~\ref{sec:dvwdesc}. DVW determines whether the wrist-camera contribution to the planning energy should be increased to facilitate non-greedy manipulation. We consider two view-weight configurations, $(1,1,1)$ and $(1,1,5)$, corresponding to equal weighting across all three cameras and a five-fold upweighting of the wrist camera, respectively. While wrist-view upweighting can improve planning during the initial grasping stage of U-shaped trajectories, it may reduce accuracy in ordinary manipulation. Therefore, we train a lightweight classifier to selectively activate wrist-view upweighting only when it is expected to improve planning accuracy.

\subsection{Training Data}
\label{app:dvw_data}

We construct the classifier training dataset using trajectories from the DROID training split~\cite{droid}. The dataset consists of two groups of trajectory clips: U-shaped clips and randomly sampled clips. For U-shaped clips, we consider successful trajectories from object manipulation families (lid manipulation, pouring, and pick-and-place) within DROID. We automatically identify trajectory segments exhibiting U-shaped motions, where the gripper first approaches an object and subsequently moves away from it. Each trajectory is first resampled to 4 fps (0.25 seconds per frame). Specifically, we identify segments spanning 4--8 frames with a turning angle greater than $60^\circ$ (i.e. the line segment between the first-frame end-effector position and the last-frame end-effector position and the line segment between the first-frame end-effector position and the second-frame end-effector position form an angle greater than $60^\circ$), a gripper closure change greater than 0.2, and a vertical motion fraction greater than or equal to 0.5 (defined as the absolute vertical displacement divided by the total displacement magnitude of the first step). Additionally, the first-step Cartesian displacement must exceed 0.12 m, and the total trajectory path length must exceed 2.5 times the straight-line distance between the first and last frames. All conditions must be satisfied for a segment to be classified as U-shaped. We particularly focus on the first frame of each identified U-shaped segment, where wrist-view upweighting is expected to be most beneficial. We collected a total of 10,677 U-shaped clips.

In addition, we randomly sample ordinary DROID trajectory clips to capture common manipulation scenarios where wrist-view upweighting may be unnecessary or detrimental. We use 14,722 randomly sampled clips to evaluate the impact of DVW on ordinary manipulation. All trajectories are partitioned into development and test sets with a 50/50 split, using a deterministic MD5 hash of each trajectory path. This trajectory-level partition prevents clips from the same trajectory from appearing in both sets. All classifier training and hyperparameter selection are performed exclusively on the development set, with the test set reserved for evaluation.

\subsection{Training Label Generation}
\label{app:dvw_labels}

Instead of relying on task-specific annotations, we derive classifier supervision directly from the relative action prediction accuracy of different view-weight configurations. For each sampled clip, we use its current observations and goal observations to perform one-step CEM planning under three configurations: $(1,1,0)$, $(1,1,1)$, and $(1,1,5)$. All configurations use the same frozen visual encoder and pretrained MEO-WM predictor. Following our standard planning setup, CEM performs 10 iterations with 300 sampled actions per iteration and retains the 10 best candidates.

We evaluate each planned action by computing the angle between its predicted 3D Cartesian displacement and the ground-truth first-step displacement derived from DROID robot state annotations. Given a predicted displacement $\hat{\mathbf{a}}_{xyz}$ and ground-truth displacement $\mathbf{a}_{xyz}$, the angular error is defined as
\begin{equation}
\theta =
\cos^{-1}
\left(
\frac{
\hat{\mathbf{a}}_{xyz}^{\top}\mathbf{a}_{xyz}
}{
\|\hat{\mathbf{a}}_{xyz}\|_2
\|\mathbf{a}_{xyz}\|_2
}
\right).
\end{equation}
We consider a planned displacement direction correct when its angular error is below $45^\circ$.

We assign a positive label ($y=1$) when the wrist-upweighted configuration $(1,1,5)$ produces a correct displacement direction while the equal-weight configuration $(1,1,1)$ does not. Conversely, we assign a negative label ($y=0$) when equal weighting produces a correct direction but wrist-view upweighting does not. Clips where both configurations succeed or both fail are excluded, since they do not provide a clear preference between the two configurations. We pool the labeled U-shaped and randomly sampled clips from the development set to train the classifier. This labeling procedure directly supervises the classifier to predict whether wrist-view upweighting is beneficial for one-step planning, without requiring task-specific labels or intermediate subgoal annotations. We only used $(1,1,1)$ and $(1,1,5)$ for labeling because we empirically found that $(1,1,0)$ and $(1,1,1)$ generally yield very similar actions, so there are no significant benefits in distinguishing between these two weights.

\subsection{Feature Extraction}
\label{app:dvw_features}

For each clip, we extract a 124-dimensional feature vector using the current and goal observations from all three camera views, together with information from an initial equal-weight CEM plan. The visual features are computed using the frozen visual encoder, requiring only one encoder pass over the six images (current and goal observations from the left, right, and wrist cameras). The features are organized into several groups.

\textbf{Wrist grasp-region features.}
We extract 55 image-based features describing the appearance of the region immediately beneath the gripper in the wrist-camera view. We define grasp regions whose widths depend on the gripper opening and compute features for both current and goal observations using core and wider bounding boxes. These features measure properties such as the fraction of pixels corresponding to a potential object, the size of the largest connected component, color differences between the grasp region and surrounding background, and local edge strength. They help determine whether a graspable object is present beneath the gripper.

\textbf{Grasp-region latent features.}
We extract 28 features from the frozen encoder's visual tokens to characterize the grasp region in representation space. These include differences between grasp-region tokens and background tokens, as well as similarities between the current and goal grasp-region representations. These features provide semantic information complementary to the image-based measurements.

\textbf{Cross-patch correspondence features.}
We extract 22 features measuring correspondence between current and goal visual tokens. For each goal-frame patch, we measure its similarity to the most closely matching current-frame patch, capturing whether visual content present in the goal can already be found in the current observation. We compute correspondence statistics across individual camera views and compare wrist-camera correspondence against the external cameras.

\textbf{Initial planning features.}
We additionally extract five features from the initial CEM plan using equal view weights $(1,1,1)$: the planned gripper state change, the magnitude of the planned Cartesian displacement, the fraction of displacement along the vertical axis, the signed vertical displacement, and the magnitude of the planned rotation. These features characterize the immediate planned motion and provide information about whether the robot is approaching a grasping stage.

\textbf{Per-camera change features.}
We extract 13 features measuring the differences between current and goal visual representations across the three camera views. For each camera, we compute the mean L1 distance between corresponding current and goal visual tokens, the mean per-patch cosine similarity, and the 10th-percentile per-patch cosine similarity, which captures the patches exhibiting the largest representation changes. We additionally compute the mean L1 distance and cosine similarity averaged over the two external cameras (left and right). Finally, we extract two features comparing the wrist camera against the external cameras: the ratio of wrist-view L1 distance to the average external-view L1 distance, and the difference between wrist-view cosine similarity and average external-view cosine similarity. These features characterize the relative changes in visual representations across camera views, providing information about which views exhibit larger differences from the goal.

\textbf{Gripper state feature.}
We additionally include the current gripper state as a single scalar feature, ranging from 0 (fully open) to 1 (fully closed). This feature provides information about the current grasping state of the robot and complements the planned gripper change extracted from the initial CEM plan.

To prevent ground-truth information leakage, we exclude features derived from ground-truth actions, goal gripper states, detected U-shape indices, or clip lengths. Missing feature values during classifier training are imputed using median values computed from the training data.

\subsection{Classifier Training}
\label{app:dvw_classifier}

Our classifier is a lightweight ensemble consisting of two decision-tree-based sub-classifiers and several automatically tuned decision thresholds (Eq. (2)).
We train our first sub-classifier as a histogram-based gradient-boosted decision tree classifier to predict the probability that wrist-view upweighting improves planning accuracy. The classifier uses 400 boosting iterations, a learning rate of 0.05, a maximum of 15 leaf nodes per tree, and an L2 regularization coefficient of 1.0. The classifier outputs a score $p_{\mathrm{DVW}}$ representing the estimated probability that $(1,1,5)$ is preferable to $(1,1,1)$.

We additionally train a second sub-classifier to identify cases where the initial equal-weight plan is already highly accurate and therefore unlikely to benefit from reweighting. This classifier uses 300 boosting iterations and predicts the probability $p_{\mathrm{veto}}$ that the equal-weight plan achieves an angular error below $15^\circ$. This precision-based veto is intended to preserve the accuracy of the original planner on ordinary manipulation, particularly when the initial action is already well aligned with the ground-truth displacement.

We clarify that the DVW classifier is inaccurately described as "random-forest-based" in two places in the main paper: line 477 of the main text and line 1 of Algorithm 1. These references should read "decision-tree-based." Specifically, the implementation uses an ensemble of histogram-based gradient-boosted decision trees, rather than a random forest. This is a terminological correction only; it does not affect the classifier's inputs, outputs, training data, or reported experimental results. We will correct both references in the camera-ready submission.

\subsection{Inference and Integration with CEM}
\label{app:dvw_inference}

At inference time, we perform standard one-step CEM planning with equal view weights (1, 1, 1) on the first planning step. The resulting initial planning features are retained for subsequent steps until gripper closure, while the classifier determines the view weights used in each subsequent planning step. Gripper closure automatically updates the stored gripper change without requiring an additional CEM pass.

Let $\Delta g$ denote the planned gripper closure change from the initial CEM plan with equal weights. The view-weight configuration is selected according to
\begin{equation}
\mathbf{w} =
\begin{cases}
(1,1,5), &
\begin{aligned}
&\Delta g \geq 0.15,\\
&p_{\mathrm{veto}} < 0.60,\\
&p_{\mathrm{DVW}} \geq 0.635,
\end{aligned}\\[2pt]
(1,1,1), & \text{otherwise}.
\end{cases}
\end{equation}
The gripper-change threshold suppresses wrist-view upweighting when the initial plan does not indicate an upcoming grasp. The veto sub-classifier prevents upweighting when the equal-weight plan is already predicted to be sufficiently accurate. Finally, the DVW score determines whether the expected benefit of upweighting is large enough to justify changing the planning objective.

When integrated with the simulated and real-robot experiments with U-shaped tasks, DVW shares the same frozen visual encoder and image preprocessing pipeline as the planner. The planned gripper change from the first planning step is retained throughout the episode to maintain a consistent decision about whether a grasp is pending, while the DVW score and precision veto are recomputed at subsequent planning steps. When wrist-view upweighting is activated, the selected weights are maintained for six consecutive planning steps to prevent rapid oscillation between configurations. Finally, once the scripted gripper-closing operation is triggered, $\Delta g$ is updated, effectively disabling wrist-view upweighting for the remainder of the episode as $\Delta g$ becomes very small, and the planner returns to equal view weights. These adjustments allow DVW to emphasize the wrist camera during the initial grasping stage and restore equal weighting after the grasp, facilitating the completion of U-shaped manipulation trajectories without explicitly specified intermediate subgoals.

\section{Experiment Details and Planned Trajectory Examples}

\subsection{One-step action prediction}

\subsubsection{Experiment procedure details}
\label{app:onestepproc}

\begin{figure}
    \centering
    \includegraphics[width=\linewidth]{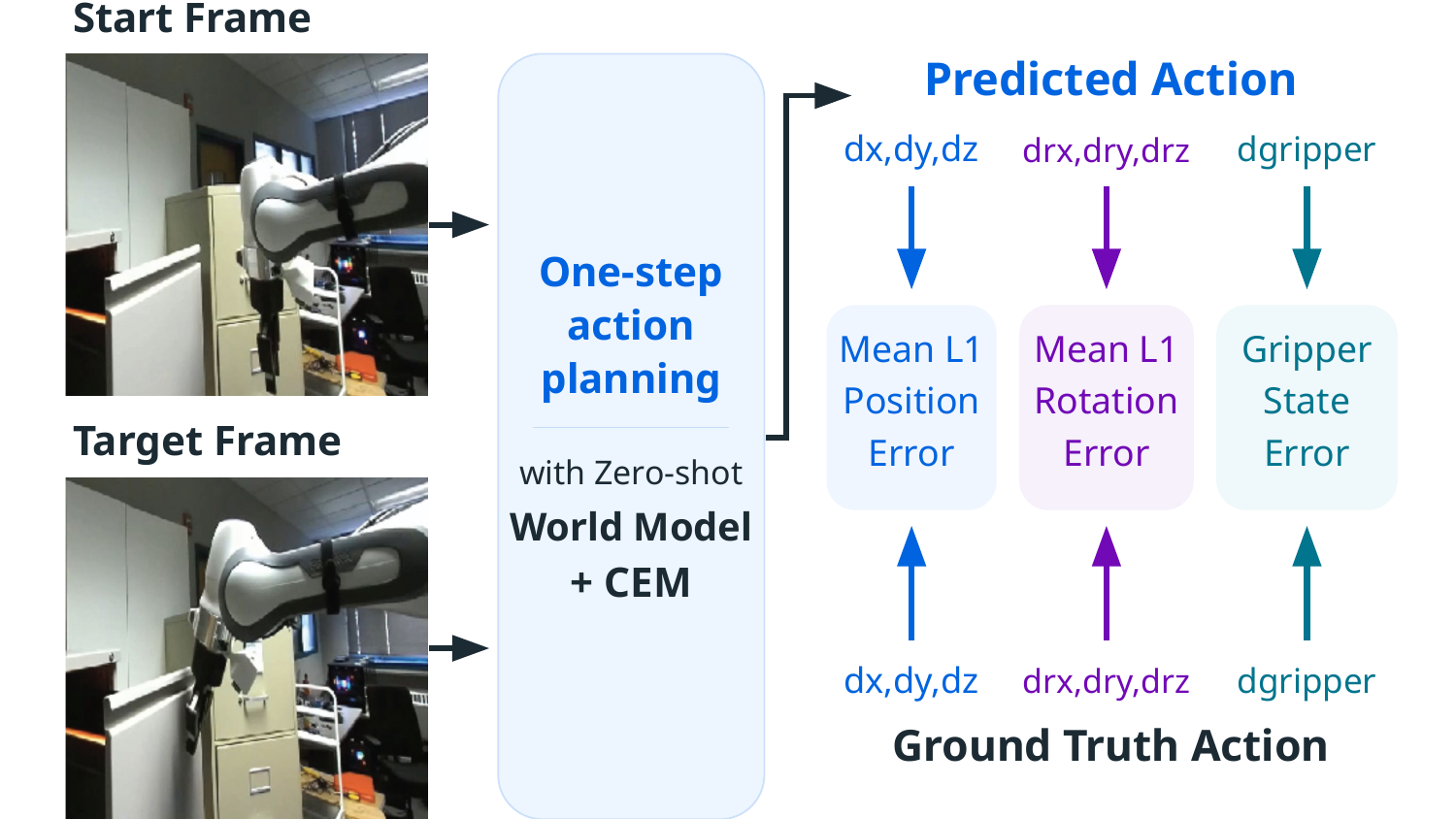}
    \caption{An illustration of the one-step action prediction evaluation. All camera views from two timesteps 0.25s apart are taken from the validation split of DROID dataset~\cite{droid}, and their encoded latents are used by each evaluated model to predict the one-step action between the two timesteps using a CEM process. The predicted actions are evaluated against the ground-truth action in position, rotation, and gripper state.}
    \label{supp:onestep}
\end{figure}

We first randomly sample 100 trajectories with lengths greater than 2 seconds from the validation split of the DROID dataset. Then, we take the first 8 frames of the trajectory at 4 FPS (i.e. 0.25 seconds between consecutive frames) and derive the ground-truth actions between each pair of consecutive frames. Each frame contains all 3 camera views. Then, we use the 7th frame as the current frame and the 8th frame as the target frame. Note that in this experiment, only the 7th frame will be provided as input to the evaluated models, as
we have experimented with including additional context (1st-6th frames and the actions that followed), but found that they do not provide significant performance benefits and substantially increase the computation cost. Each evaluated model is then required to perform one-step action prediction using a CEM process of 10 iterations with 300 samples each, where each sample is a 7-dimensional action. The predicted 7-dimensional action is then compared against the ground-truth action between the 7th and 8th frame: we record the mean L1 error between the first 3 dimensions (3D end-effector position), the next 3 dimensions (3D end-effector rotation), and the last dimension (gripper state change). We also record the computation cost of a single predictor prediction in FLOPs and wall clock time of predictor forward passes. An illustration of the experiment procedure is available in Figure~\ref{supp:onestep}.

\subsubsection{Baselines and ablations}
\label{app:onestepbaseline}

In this one-step action prediction experiment, we comprehensively evaluate \modelname{} against single-view and multi-view baselines, efficiency baselines, and ablations. Note that all compared models use the same frozen V-JEPA-2.1 ViT-L encoder and are trained with the same training objective as \modelname{} for fairness of comparison.

\paragraph{Single-view baselines} for V-JEPA-based zero-shot robotics planning:

\begin{itemize}
    \item 1-view V-JEPA-AC (left view only), identical implementation and training to the original paper~\cite{vjepa2} except for replacing the encoder with the same encoder as \modelname{} and using the same 24-layer block-causal ViT-L for the predictor architecture (but no query tokens, and all tokens go through all layers) for fairness of comparison.
    \item 1-view V-JEPA-AC (right view only), same as above but using the right camera view instead of the left camera view.
    \item 1-view V-JEPA-AC (wrist view only), same as above but using the wrist camera view.
\end{itemize}

\paragraph{Multi-view baselines} for V-JEPA-based zero-shot robotics planning:

\begin{itemize}
    \item V-JEPA-AC-3V (RoboJEPA~\cite{zholus2026robojepa}): Extension of 1-view V-JEPA-AC to 3 views following RoboJEPA~\cite{zholus2026robojepa}, where we concatenate visual tokens from all 3 views and then feed into a 24-layer ViT-L predictor with an architecture identical to that of V-JEPA-AC.
    \item V-JEPA-AC-3V-12L: same as above, but the predictor only has 12 layers instead of 24. It cuts predictor compute by about half compared to V-JEPA-AC-3V, but is still significantly more computationally costly than 1-view V-JEPA-AC or \modelname{}.
    \item V-JEPA-AC-2V (Duet-DINO~\cite{duetdino}): Extension of 1-view V-JEPA-AC to 2 views (right-view and wrist-view), which is very similar to the V-JEPA-based implementation of Duet-DINO~\cite{duetdino} that uses only right-view and wrist-view. We again concatenate visual tokens from the 2 views and then feed into a 24-layer ViT-L predictor with an architecture identical to that of V-JEPA-AC.
\end{itemize}

\paragraph{Efficiency baselines:} These are multi-view baselines made computationally efficient (to roughly the same compute as \modelname{}) through other means like Q-Former, layer reduction, and token dropping.
\begin{itemize}
    \item Q-Former~\cite{li2023blip2}: Replacing the compressor layer of \modelname{} with a Q-Former-style cross-attention, where 64 trainable query tokens cross-attend to the 768 visual tokens from 3 camera views. Then, only the 64 query tokens and the projected state/action token pass through the middle 22 layers of the predictor, which are the same temporally block-causal layers as the processor of \modelname{}. The final layer (the decompressor) is again a Q-Former-style cross-attention where the queries are the 768 raw unprocessed visual tokens and they cross-attend to outputs of the middle layers from the current timestep and all previous timesteps. The output of the final cross-attention is used as the model's final prediction of the future representations of the visual tokens.
    \item V-JEPA-3V-4L: Same as V-JEPA-AC-3V but the predictor transformer only has 4 layers. This is a computationally efficient version of V-JEPA-AC-3V through layer reduction, and it has roughly the same compute in FLOPs as \modelname{}.
    \item V-JEPA-3V-RD92-12L: Same as V-JEPA-AC-3V-12L, but randomly drop 164 out of 256 visual tokens per camera view (so 92 visual tokens remain per camera view, 276 total tokens across 3 views, dropping 64\% of the visual tokens) at the input layer of the predictor, such that it has roughly the same FLOPs as \modelname{}. The remaining visual tokens retain their pre-drop RoPE positions (3d position of view, X, Y) when passed into the predictor ViT. During training, each trajectory independently samples the remaining tokens. During inference, the set of remaining tokens is randomly determined once, then remains fixed throughout the entire CEM process to allow consistent planning. The predicted future representations of the 276 tokens are compared with the corresponding 276 tokens of the encoded target views to obtain energy for CEM.
    \item V-JEPA-3V-AD92-12L:  Same as V-JEPA-3V-RD92-12L, but instead of randomly selecting 92 out of 256 tokens for each camera view, we select the 92 tokens with the largest L1-norm encoded representation (i.e. activation-drop instead of random-drop).
\end{itemize}

\paragraph{Architectural Ablations of \modelname{}:}

\begin{itemize}
    \item \modelname{} 128Q: \modelname{} with 128 query tokens instead of 64
    \item \modelname{} No-skip: \modelname{} but with no skip-connections for visual tokens between compressor and decompressor layers. The decompressor layer directly takes in the visual tokens output by the encoder instead of the visual tokens that passed through the compressor layer. 
\end{itemize}

\subsubsection{Extended results}
\label{app:clock}

We show the full results of this experiment in Table~\ref{tab:onestepres}, including computation in FLOPs and wall-clock time measured on one Nvidia A100 GPU for one forward pass with 300 predictions batched, the mean L1 errors for Position, Rotation, and Gripper between the predicted and ground-truth actions, and tradeoff metrics (product of GFLOPs and each error, which is a performance-efficiency tradeoff metric used in recent efficiency-oriented works~\cite{brigato2026nochampions,he2018amc}). Note that the mean L1 errors for Position and Rotation are calculated by $\frac{1}{3}(|\hat{dx}-dx|+|\hat{dy}-dy|+|\hat{dz}-dz|)$, i.e. the mean of the absolute error across 3 dimensions, then averaged across all 100 trajectories.

\begin{table*}[]
    \centering
    \footnotesize
\begin{tabular}{lcccccccc}
\toprule
 & \multirow{2}{*}{GFLOPs} & \multirow{2}{*}{\makecell{Wall Clock\\Time (ms)}} & \multicolumn{2}{c}{Position} & \multicolumn{2}{c}{Rotation} & \multicolumn{2}{c}{Gripper} \\
\cmidrule(lr){4-5} \cmidrule(lr){6-7} \cmidrule(lr){8-9}
 & & & \makecell{L1\\Error} & \makecell{Error $\times$\\GFLOPs} & \makecell{L1\\Error} & \makecell{Error $\times$\\GFLOPs} & \makecell{L1\\Error} & \makecell{Error $\times$\\GFLOPs} \\
\midrule
MEO-WM & \underline{87.8} & 246 & 0.0087 & \textbf{0.77} & 0.0480 & \underline{4.21} & \textbf{0.0410} & \textbf{3.60} \\
MEO-WM 128Q & 177 & 358 & 0.0089 & 1.58 & 0.0510 & 9.03 & \underline{0.0454} & 8.04 \\
MEO-WM Noskip & \underline{87.8} & 246 & 0.0102 & \underline{0.90} & 0.0473 & \textbf{4.15} & 0.0686 & 6.02 \\
Q-Former & \textbf{61.5} & \textbf{163} & 0.0174 & 1.07 & 0.0821 & 5.05 & 0.1170 & 7.20 \\
VJEPA-AC & 163 & 410 & 0.0108 & 1.76 & 0.0840 & 13.69 & 0.2345 & 38.22 \\
VJEPA-AC (right view) & 163 & 410 & 0.0135 & 2.20 & 0.0878 & 14.31 & 0.2939 & 47.91 \\
VJEPA-AC (wrist view) & 163 & 410 & 0.0434 & 7.07 & 0.0770 & 12.55 & 0.0544 & 8.87 \\
VJEPA-AC-2V (R+W) & 339 & 919 & 0.0154 & 5.22 & 0.0423 & 14.34 & 0.0717 & 24.31 \\
VJEPA-AC-3V & 527 & 1485 & \textbf{0.0068} & 3.57 & \textbf{0.0280} & 14.76 & 0.0591 & 31.15 \\
VJEPA-AC-3V-12L & 263 & 729 & \underline{0.0074} & 1.95 & \underline{0.0290} & 7.63 & 0.0594 & 15.62 \\
VJEPA-AC-3V-4L & 90.4 & 250 & 0.0228 & 2.06 & 0.0611 & 5.52 & 0.0565 & \underline{5.11} \\
VJEPA-AC-3V-AD92-12L & 88.9 & \underline{206} & 0.0325 & 2.89 & 0.0925 & 8.22 & 0.1150 & 10.22 \\
VJEPA-AC-3V-RD92-12L & 88.9 & \underline{206} & 0.0203 & 1.80 & 0.0534 & 4.75 & 0.1675 & 14.89 \\
\bottomrule
\end{tabular}
    \caption{Full numerical results for the one-step action prediction experiment. \modelname{} demonstrates strong performance-efficiency tradeoff.}
    \label{tab:onestepres}
\end{table*}

We present the full numerical results in Table~\ref{tab:onestepres}. Overall, \modelname{} achieves the best performance-efficiency tradeoff on 2 out of 3 error metrics (position, gripper state) as measured by the product of GFLOPs and error, and second-best tradeoff in rotation (only slightly behind the no-skip ablation). In contrast, the 1-view V-JEPA-AC baselines for each of the 3 views perform worse than \modelname{} on all 3 error metrics while also requiring significantly more compute (almost double FLOPs). Although 3-view baselines (V-JEPA-AC-3V and V-JEPA-AC-3V-12L) demonstrate very low prediction error for position and rotation, all 2-view and 3-view baselines (V-JEPA-AC-2V, V-JEPA-AC-3V and V-JEPA-AC-3V-12L) incur significantly more compute than \modelname{} and single-view baselines, making them hard to deploy due to long planning latency. For the efficiency baselines where we reduce compute of baseline methods to a level similar to that of \modelname{}, all 4 compared methods yield significantly larger errors, showing that \modelname{} is a better way to achieve computational efficiency compared to Q-Former, layer reduction and token dropping. Ablation studies show that including more query tokens in \modelname{} increases compute but yields similar performance, and removing the skip connection results in worse performance in position and gripper (and only very marginally better performance in rotation), thus justifying \modelname's design choices.

\subsection{Simulated Experiments}
\label{app:simulated}

All simulated experiments in this paper are conducted via Sim-Evals environment~\cite{jain_sim_evals} (\url{https://github.com/arhanjain/sim-evals}). We set up the scenes and create an automated loop between the simulator and the planner to iterate between observation, planning and execution of robotic actions. 
Each planning step's CEM has 10 iterations with 300 samples each. The initial CEM mean and variance for the 3 Cartesian positional action dimensions are 0 and 0.1, while the initial mean and variance for the 3 rotational dimensions are 0 and 0.3. During CEM, each positional action dimension is capped at 0.05 (m) in absolute value and each rotational dimension is capped at 0.3 (radian) in absolute value.

\subsubsection{Grasp Cube}

\begin{figure*}[p]
    \centering
    \includegraphics[width=\linewidth]{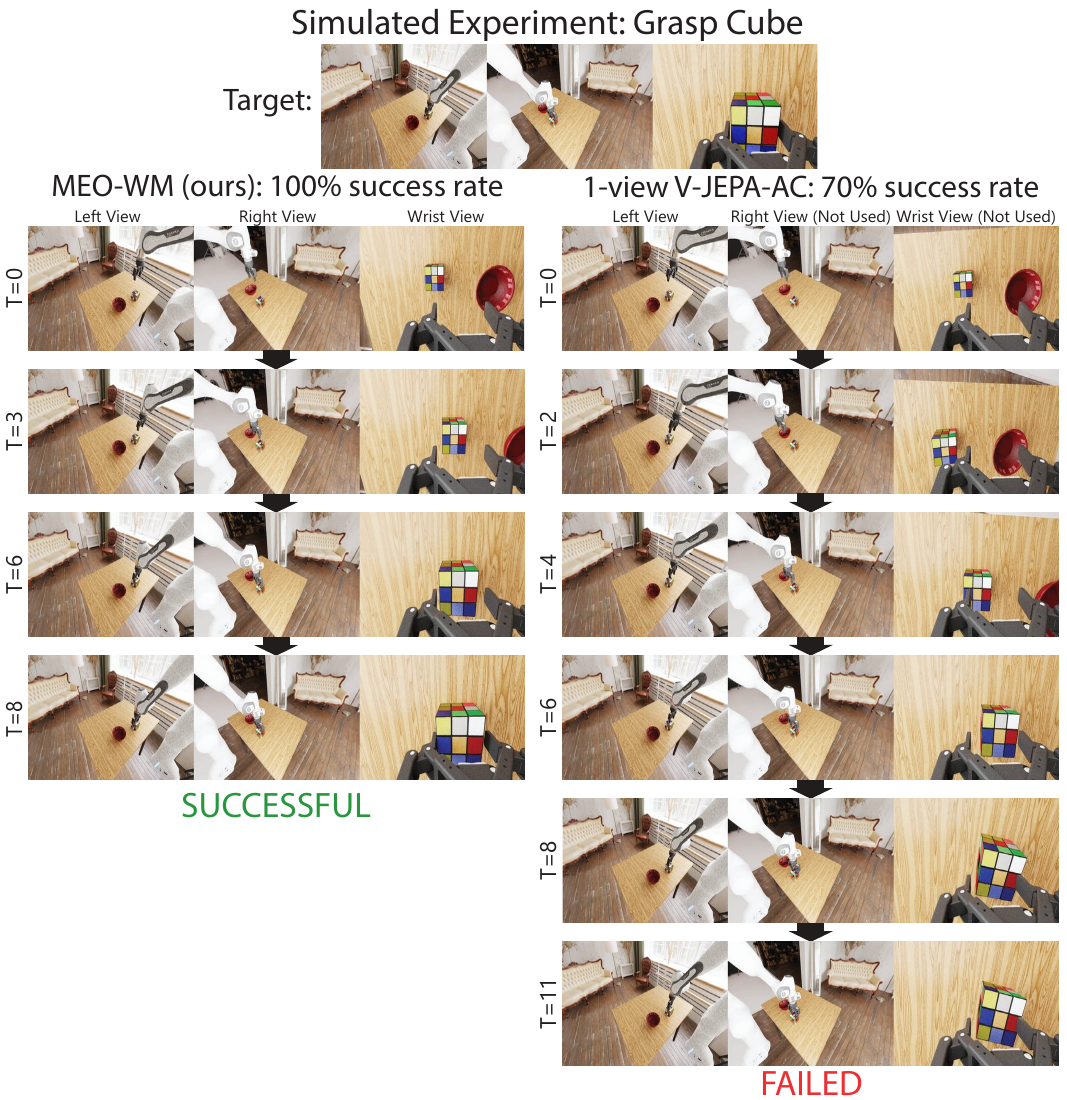}
    \caption{Example trajectories from the cube grasping experiment in the simulated environment, one from each evaluated model. Each model was tested 10 times with different CEM random seeds, and the success of each trial is determined by whether the cube is between the gripper bars at the end. The 1-view model example here failed because the right bar of the gripper is stuck on top of the cube.
    }
    \label{suppfig:sim-cube}
\end{figure*}

In this experiment, the goal is to move the gripper over the cube such that the cube will be grasped if the gripper closes. We evaluate both 1-view V-JEPA-AC and \modelname{} on this task. Each model was tested 10 times with different CEM random seeds. Unlike the other simulated grasping tasks, the large-cube experiment does not use an automated close-and-lift procedure. Instead, success is determined by whether the cube is positioned between the gripper fingers after 12 planning steps. \modelname{} achieved a 100\% success rate while 1-view V-JEPA-AC only achieved 70\% success rate on this relatively simple task. We show an example trajectory planned by each model in Figure~\ref{suppfig:sim-cube}. The trajectories planned by \modelname{} in this task are always quite straight and smooth, while the trajectories planned by 1-view V-JEPA-AC are often quite unstable and wobbly and result in 3/10 failures having a gripper bar stuck on top of the cube, showing the model's relative weakness in accurate 3D position control.

\subsubsection{Grasp hidden banana}

\begin{figure*}[p]
    \centering
    \includegraphics[width=\linewidth]{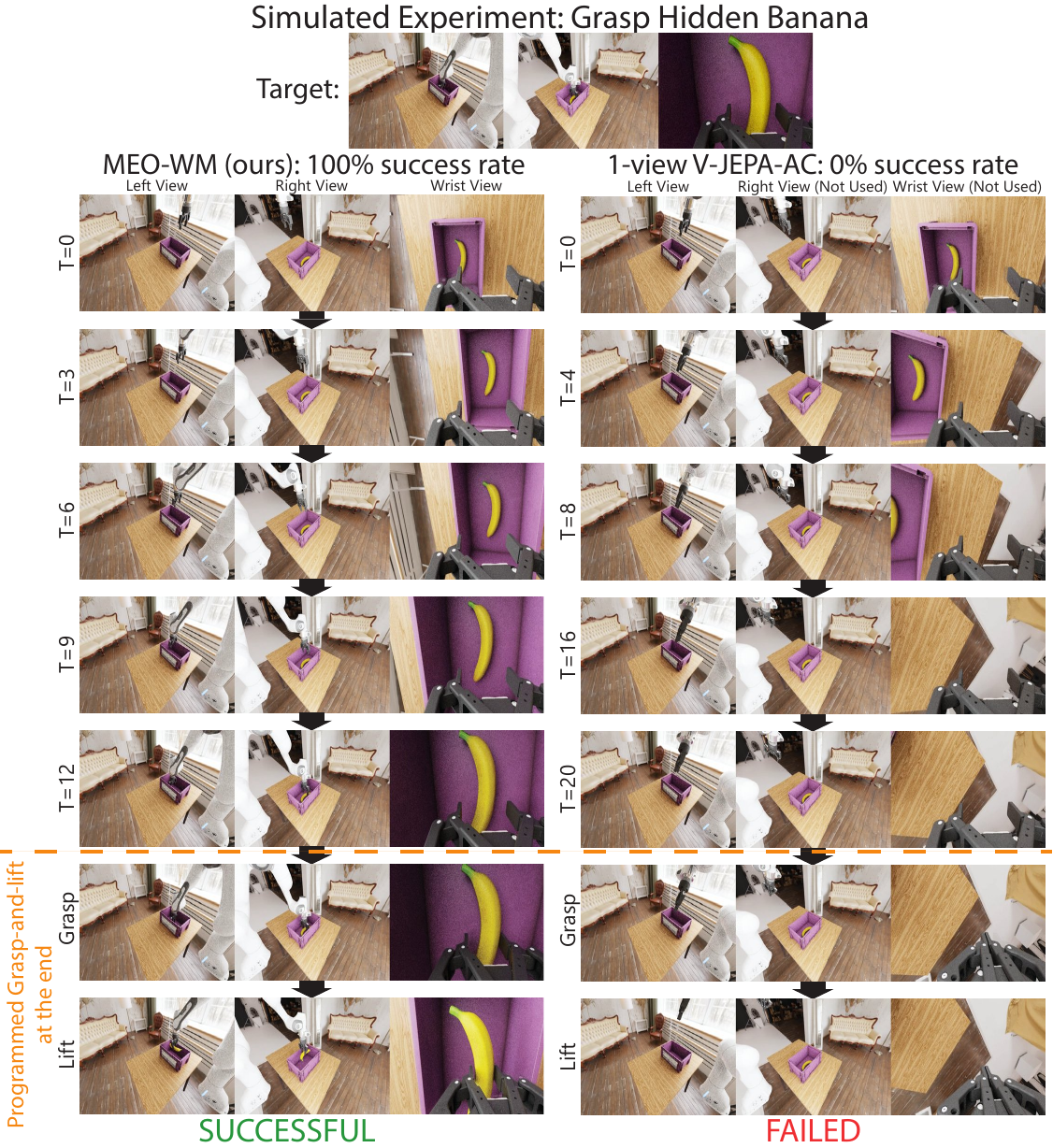}
    \caption{Example trajectories from the Grasping-Hidden-Banana experiment in the simulated environment, one from each evaluated model. Each model was tested 10 times with different CEM random seeds, and at the end the robot is manually programmed to close the gripper and lift up the gripper. The success of each trial is determined by whether the banana is grasped and lifted up at the end. As we can see, the 1-view model has a hard time finding the target since the banana is occluded in the left view.}
    \label{suppfig:sim-hidden}
\end{figure*}

In this experiment, the goal is to move the gripper over the toy banana that is hidden inside the purple box. We evaluate both 1-view V-JEPA-AC and \modelname{} on this task. Each model was tested 10 times with different CEM random seeds. After 20 steps, we programmatically force the robot arm to take a "grasp-and-lift" action, where the gripper closes and then the arm is lifted up. The success of each trial is determined by whether the banana is lifted up by the grasp-and-lift. \modelname{} achieved a 100\% success rate while 1-view V-JEPA-AC was never successful, which was expected as the banana is hidden inside the box and cannot be seen from the left view. When 3 views are available, however, the banana can be clearly seen from the wrist view and partially seen from the right view, which explains \modelname{}'s strong performance in this task. We show an example trajectory planned by each model in Figure~\ref{suppfig:sim-hidden}.

\subsubsection{Grasp rotated banana}

\begin{figure*}[p]
    \centering
    \includegraphics[width=\linewidth]{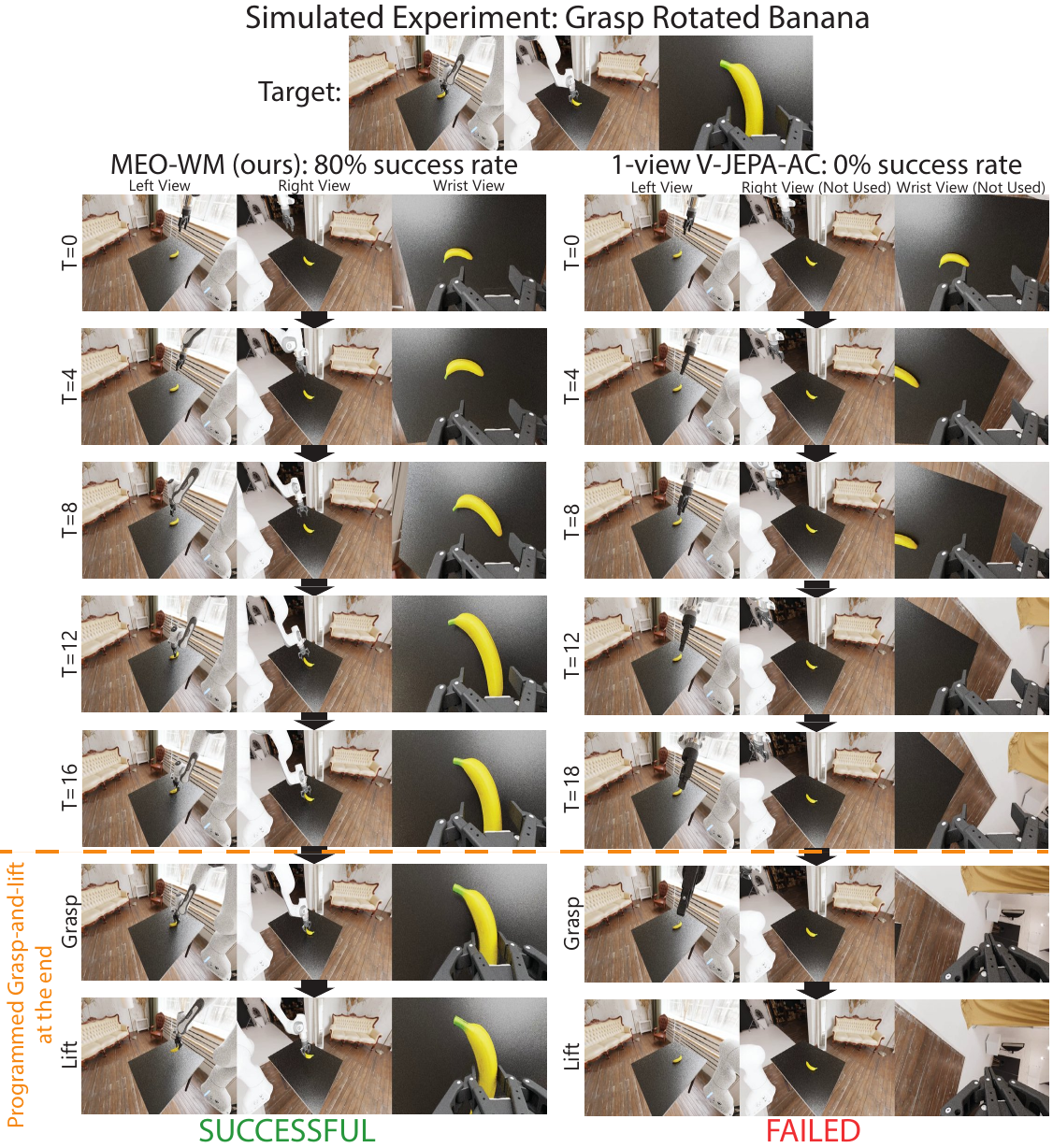}
    \caption{Example trajectories from the Grasping-Rotated-Banana experiment in the simulated environment, one from each evaluated model. Each model was tested 10 times with different CEM random seeds, and at the end the robot is manually programmed to close the gripper and lift up the gripper. The success of each trial is determined by whether the banana is grasped and lifted up at the end. This experiment shows that the 1-view baseline has a hard time accurately controlling both the position and rotation of the robotic arm and gripper.}
    \label{suppfig:sim-rotated}
\end{figure*}

In this experiment, the goal is to move the gripper over the toy banana that is rotated sideways. This task requires precise control and planning of both 3D position and rotation of the robot arm. We evaluate both 1-view V-JEPA-AC and \modelname{} on this task. Each model was tested 10 times with different CEM random seeds. After 20 steps, we programmatically force the robot arm to take a "grasp-and-lift" action, where the gripper closes and then the arm is lifted up. The success of each trial is determined by whether the banana is lifted up by the grasp-and-lift. \modelname{} achieved an 80\% success rate while 1-view V-JEPA-AC was never successful. This experiment clearly demonstrates the superior capabilities of \modelname{} in precise 3D position and rotation control and planning while also requiring less compute than the 1-view V-JEPA-AC baseline. We show an example trajectory planned by each model in Figure~\ref{suppfig:sim-rotated}.

\subsubsection{200 Random Scenes}
\label{app:200scenes}

In order to comprehensively test the models' capabilities in grasping various objects under different settings, we programmatically generate 200 random simulated scenes. Each scene has a randomly selected background from 2 backgrounds (living room, game room), a randomly selected tabletop texture from 3 textures (Oak, Walnut\_Planks, Black\_Matte), and a random number of objects (1-3 objects) on the table. Each object is randomly selected from a bowl, a banana, and a Rubik cube without repetition. Each object is then assigned a random position on the table, a random size, and a random orientation. The object to be picked up is placed first, and then each later object is placed at least 20cm away from all previously placed objects. A target frame is automatically generated by programmatically navigating the gripper to be around the target object, using the ground-truth coordinate of the target. All background, tabletop texture, and objects are used from sim-evals Github Repository~\cite{jain_sim_evals} and downloaded from IsaacSim's Amazon S3 storage~\cite{mittal2025isaaclab}.

\begin{figure*}[p]
    \centering
    \includegraphics[width=\linewidth]{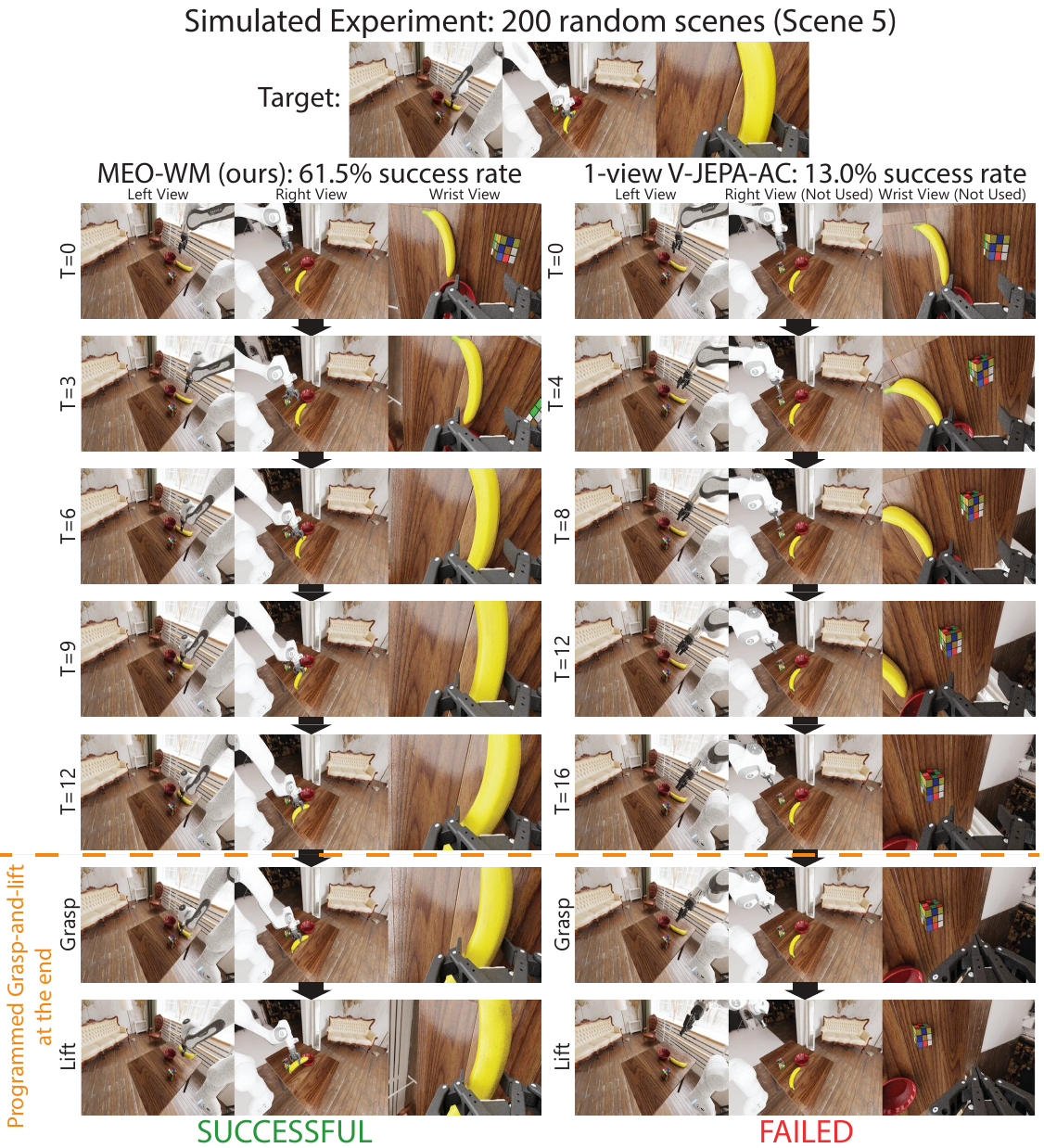}
    \caption{Example trajectories from Scene 5 of the 200-random-scene experiment in the simulated environment, one from each evaluated model. Each model was tested once on each of the 200 scenes, and at the end the robot is manually programmed to close the gripper and lift up the gripper. The success of each trial is determined by whether the target object is grasped and lifted up at the end. In this particular scene, the goal is to grasp the banana.}
    \label{suppfig:sim-r5}
\end{figure*}

\begin{figure*}[p]
    \centering
    \includegraphics[width=\linewidth]{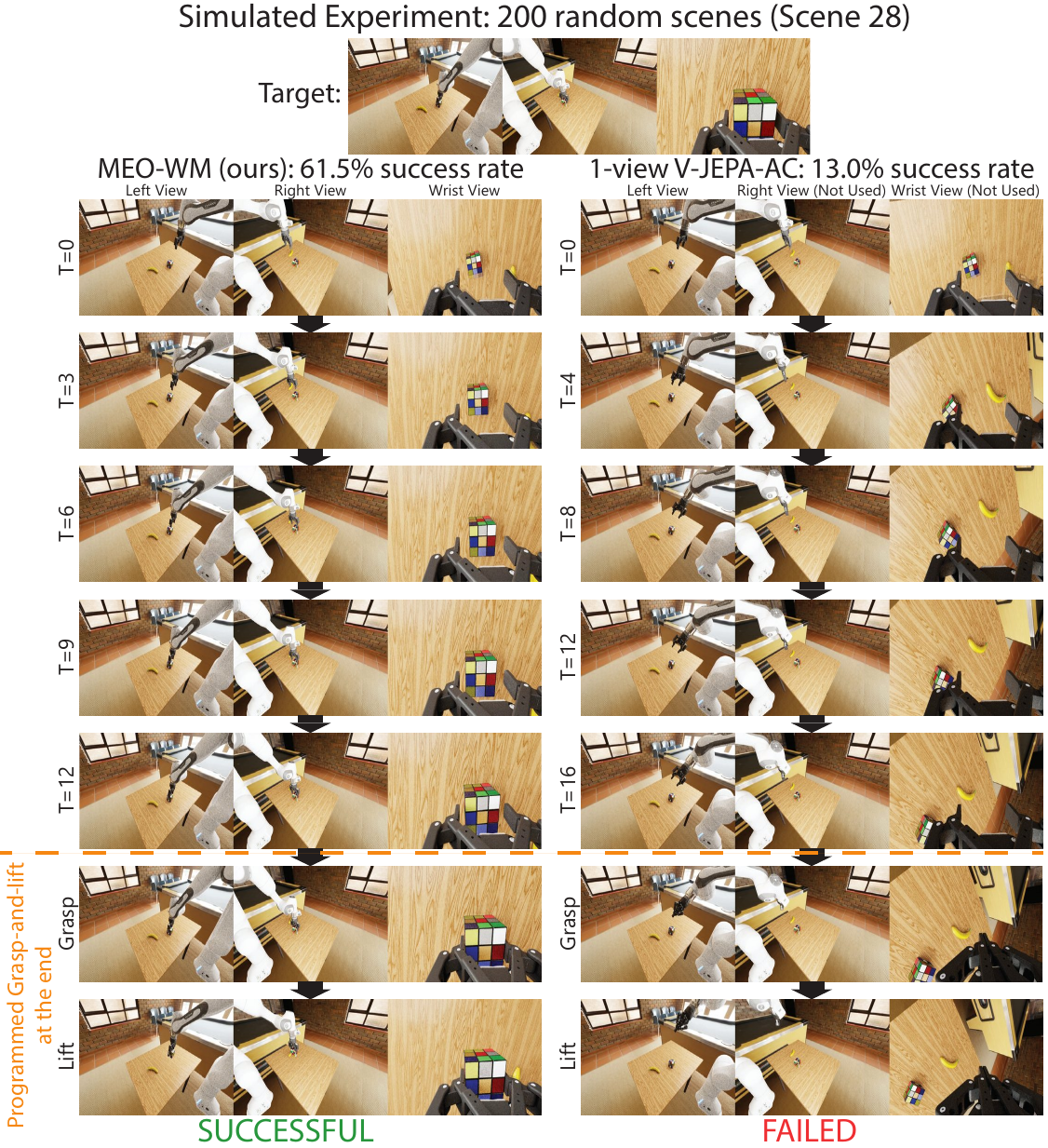}
    \caption{Example trajectories from Scene 28 of the 200-random-scene experiment in the simulated environment, one from each evaluated model. Each model was tested once on each of the 200 scenes, and at the end the robot is manually programmed to close the gripper and lift up the gripper. The success of each trial is determined by whether the target object is grasped and lifted up at the end. In this particular scene, the goal is to grasp the cube.}
    \label{suppfig:sim-r28}
\end{figure*}

We evaluate \modelname{} against 1-view V-JEPA-AC baseline on the same 200 randomly generated scenes, with 1 trial per scene. For each scene, the simulation is run for 16 planning steps, then the gripper is programmed to close and the arm is lifted straight upward just like in previous tasks. Success is automatically determined by whether the center of the target object is lifted upwards at the end. We show the 2 models' planned trajectories on 2 of the 200 scenes in Figures~\ref{suppfig:sim-r5} and~\ref{suppfig:sim-r28}. \modelname{} achieved a 61.5\% success rate, significantly outperforming the 1-view V-JEPA-AC baseline which only had a 13\% success rate. This experiment clearly demonstrated \modelname{}'s superior planning capabilities, strong generalizability and robustness when applied zero-shot to different backgrounds and scene setups.

\subsection{Real Robot Experiments}
\label{app:real}

For the real-robot experiments, we set up a Franka robot arm with a Robotiq gripper attached to its end, with two cameras on the left and right and a third camera tied to the wrist of the robot arm, exactly following the DROID setup~\cite{droid}. For each experiment, the target image is obtained by manually controlling the robot arm to the designated pose. A photo of the camera/robot setup is shown in the figure below. Note that all images/videos shown regarding the real robot experiments are from recorded real-world videos, but generative AI tools may be used exclusively to blur or remove content on the whiteboard background only. The CEM process hyperparameters are identical to those in the simulated experiment detailed in Appendix~\ref{app:simulated}.

\includegraphics[width=0.5\linewidth]{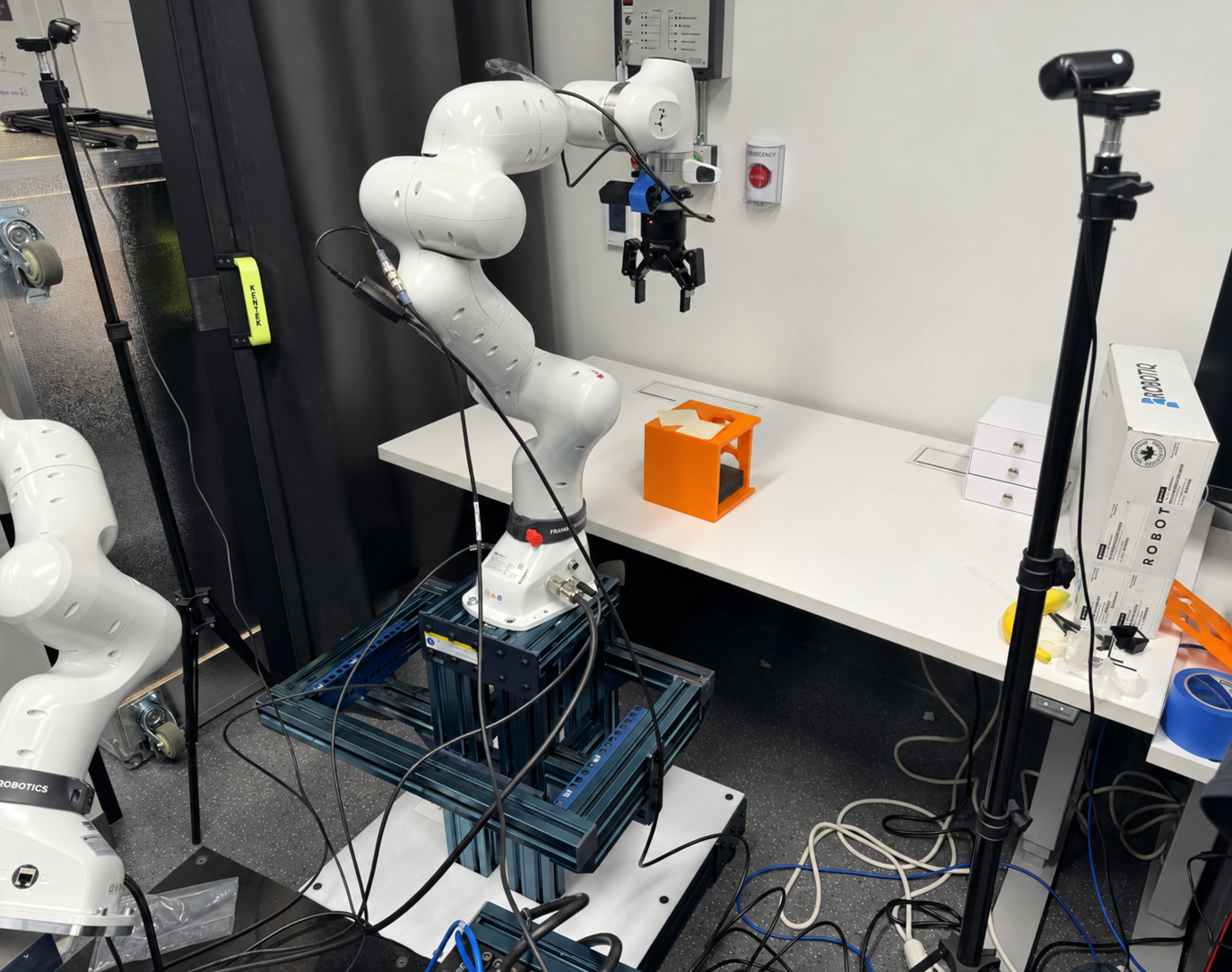}

\subsubsection{Grasping toy pineapple: short-range 1}

\begin{figure*}[p]
    \centering
    \includegraphics[width=\linewidth]{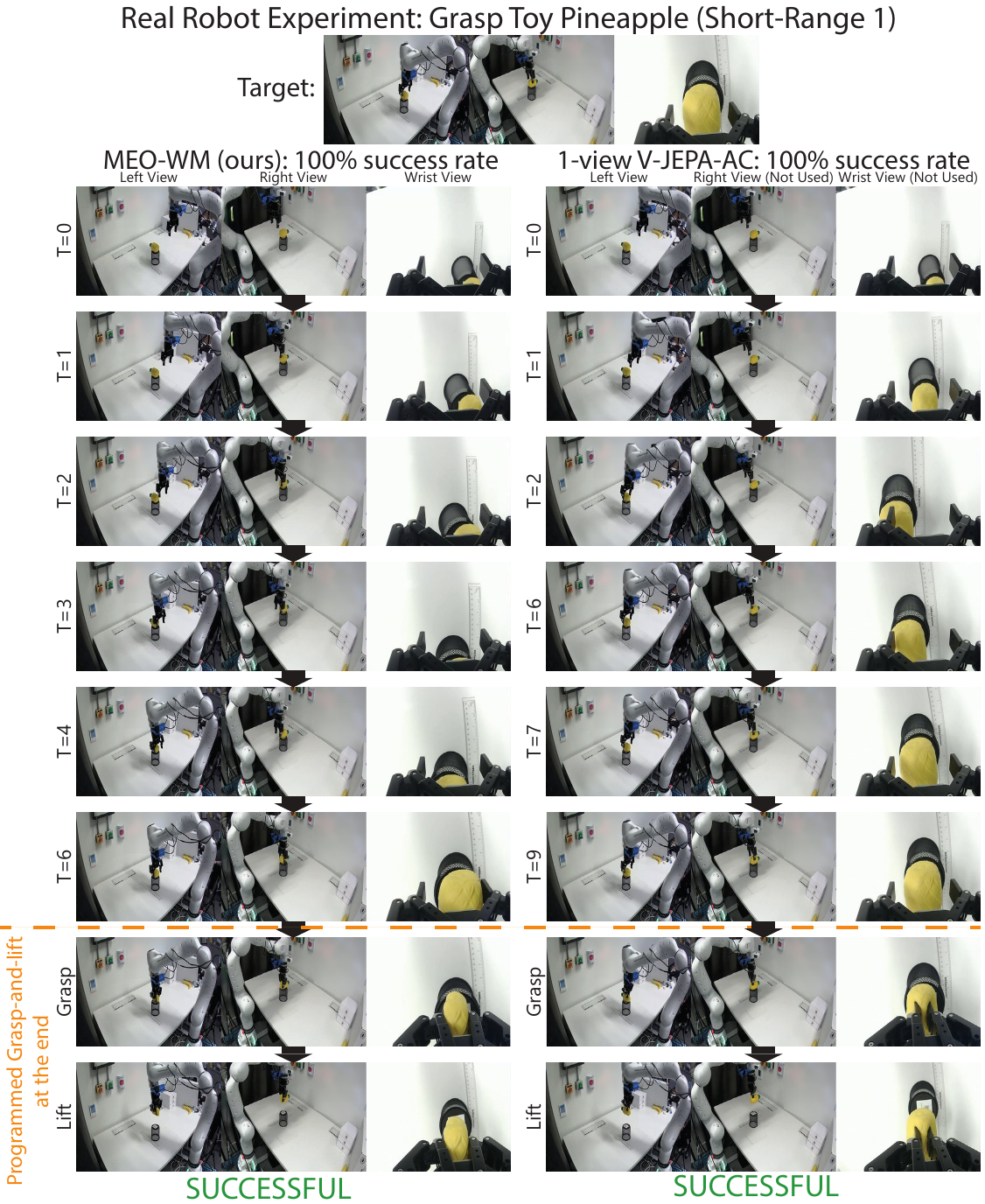}
    \caption{Example trajectories from the Grasping-Toy-Pineapple (short-range 1) experiment on the real robot, one from each evaluated model. Each model was tested 5 times. The robot is manually programmed to close the gripper and lift up the gripper when either the target pose is reached or when the maximum allowed steps are used. The success of each trial is determined by whether the toy pineapple is grasped and lifted up at the end. This is a relatively simple task and both evaluated models achieved perfect success rates.}
    \label{suppfig:real-easy}
\end{figure*}

We first evaluate both models on a very simple grasping task on the real robot. The toy pineapple is placed on top of a jar that is relatively close to the gripper's initial position, and the left view alone provides a clear view of the pineapple position. Each model was tested 5 times. The robot is manually programmed to close the gripper and lift up the gripper when either the target pose is reached, when the maximum allowed steps are used, or when the robot arm is stuck in a back-and-forth movement far away from the target. The success of each trial is determined by whether the toy pineapple is lifted up by the grasp-and-lift. Both models achieved a 100\% success rate on this simple task, indicating that both models adapt well to the real-world environment, and show that our 1-view V-JEPA-AC model is a well-trained, competitive baseline. We show an example trajectory planned by each model in Figure~\ref{suppfig:real-easy}.

\subsubsection{Grasping toy pineapple: short-range 2}

\begin{figure*}[p]
    \centering
    \includegraphics[width=\linewidth]{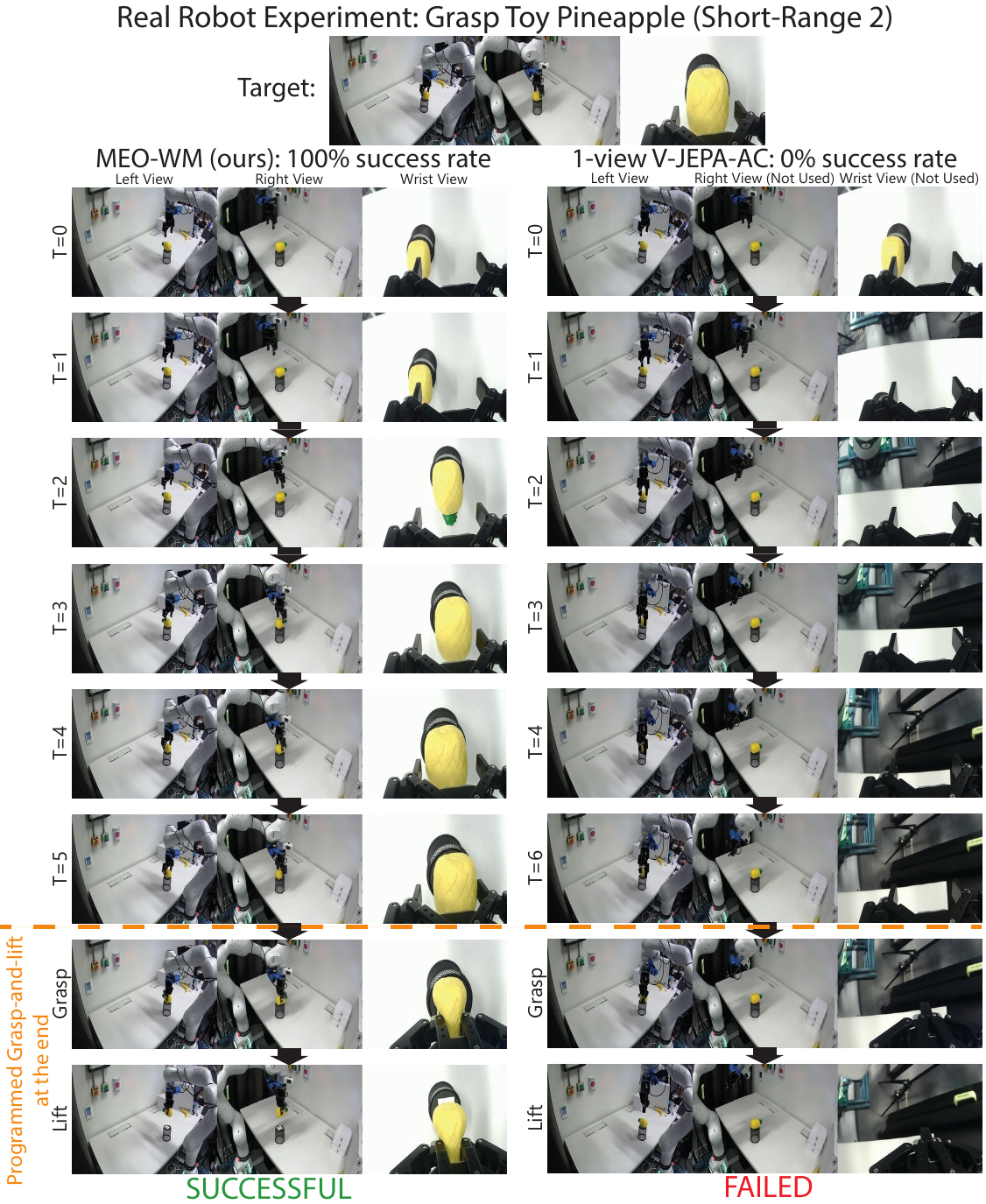}
    \caption{ Example trajectories from the Grasping-Toy-Pineapple (short-range 2) experiment on the real robot, one from each evaluated model. Each model was tested 5 times. The robot is manually programmed to close the gripper and lift up the gripper when either the target pose is reached or when the maximum allowed steps are used. The success of each trial is determined by whether the toy pineapple is grasped and lifted up at the end. This setting is confusing to the 1-view model because the left camera view, the gripper, and the pineapple form a straight line, which makes it difficult for the 1-view model to accurately assess depth. As shown in the example, the 1-view model fails because it perceived the pineapple to be closer to the camera than it actually is. \modelname{} was not confused because the depth was easy to see from other views.}
    \label{suppfig:real-conf}
\end{figure*}

In this experiment, the goal is to move the gripper over the toy pineapple, which is placed in a location such that its XY position forms a straight line with the XY position of the gripper's initial location and the left camera. This setup is confusing to the left view because, when viewed from the left camera alone, the pineapple looks straight below the gripper, while in reality the pineapple is farther away from the camera's viewpoint. This task tests the planning model's capabilities to perform accurate depth perception. We evaluate both 1-view V-JEPA-AC and \modelname{} on this task. Each model was tested 5 times. The robot is manually programmed to close the gripper and lift up the gripper when either the target pose is reached, when the maximum allowed steps are used, or when the robot arm is stuck in a back-and-forth movement far away from the target. The success of each trial is determined by whether the toy pineapple is lifted up by the grasp-and-lift. \modelname{} achieved a 100\% success rate while 1-view V-JEPA-AC was never successful. This experiment clearly shows the importance of multi-view input on depth perception. We show an example trajectory planned by each model in Figure~\ref{suppfig:real-conf}.

\subsubsection{Grasping toy pineapple: long range}

\begin{figure*}[p]
    \centering
    \includegraphics[width=\linewidth]{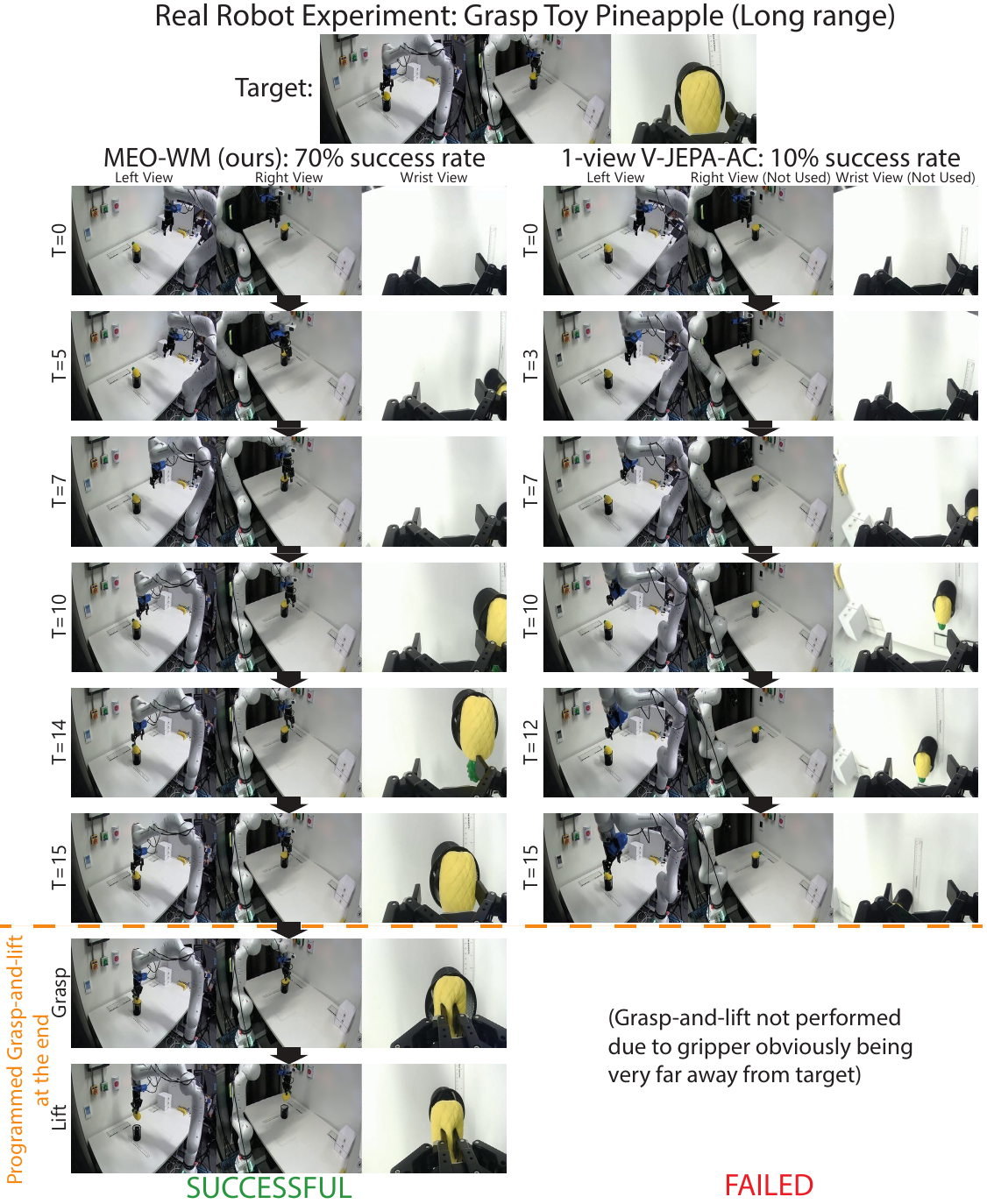}
    \caption{Example trajectories from the Grasping-Toy-Pineapple (long range) experiment on the real robot, one from each evaluated model. Each model was tested 10 times. The robot is manually programmed to close the gripper and lift up the gripper when either the target pose is reached or when the maximum allowed steps are used (15 steps). The success of each trial is determined by whether the toy pineapple is grasped and lifted up at the end. This task is challenging because it requires relatively more steps to complete, and the target pineapple is initially not in view from the wrist camera. Nevertheless, \modelname{} was able to complete the task with high success rate, while the 1-view V-JEPA-AC baseline struggles.}
    \label{suppfig:real-long}
\end{figure*}

In this experiment, the goal again is to move the gripper over the toy pineapple, which is placed in a location far away from the initial gripper location (the pineapple is not even within view of the wrist camera at the initial position). This task tests the planning model's planning capability and consistency on longer-horizon tasks. We evaluate both 1-view V-JEPA-AC and \modelname{} on this task. Each model was tested 10 times. The robot is manually programmed to close the gripper and lift up the gripper when either the target pose is reached, when the maximum allowed steps are used, or when the robot arm is stuck in a back-and-forth movement far away from the target. The success of each trial is determined by whether the toy pineapple is lifted up by the grasp-and-lift. \modelname{} achieved a 70\% success rate while 1-view V-JEPA-AC only achieved a 10\% success rate. This experiment demonstrates \modelname{}'s superior capabilities in challenging tasks that require more steps to accomplish. We show an example trajectory planned by each model in Figure~\ref{suppfig:real-long}.

\subsubsection{Precise Peg Insertion}

\begin{figure*}[p]
    \centering
    \includegraphics[width=\linewidth]{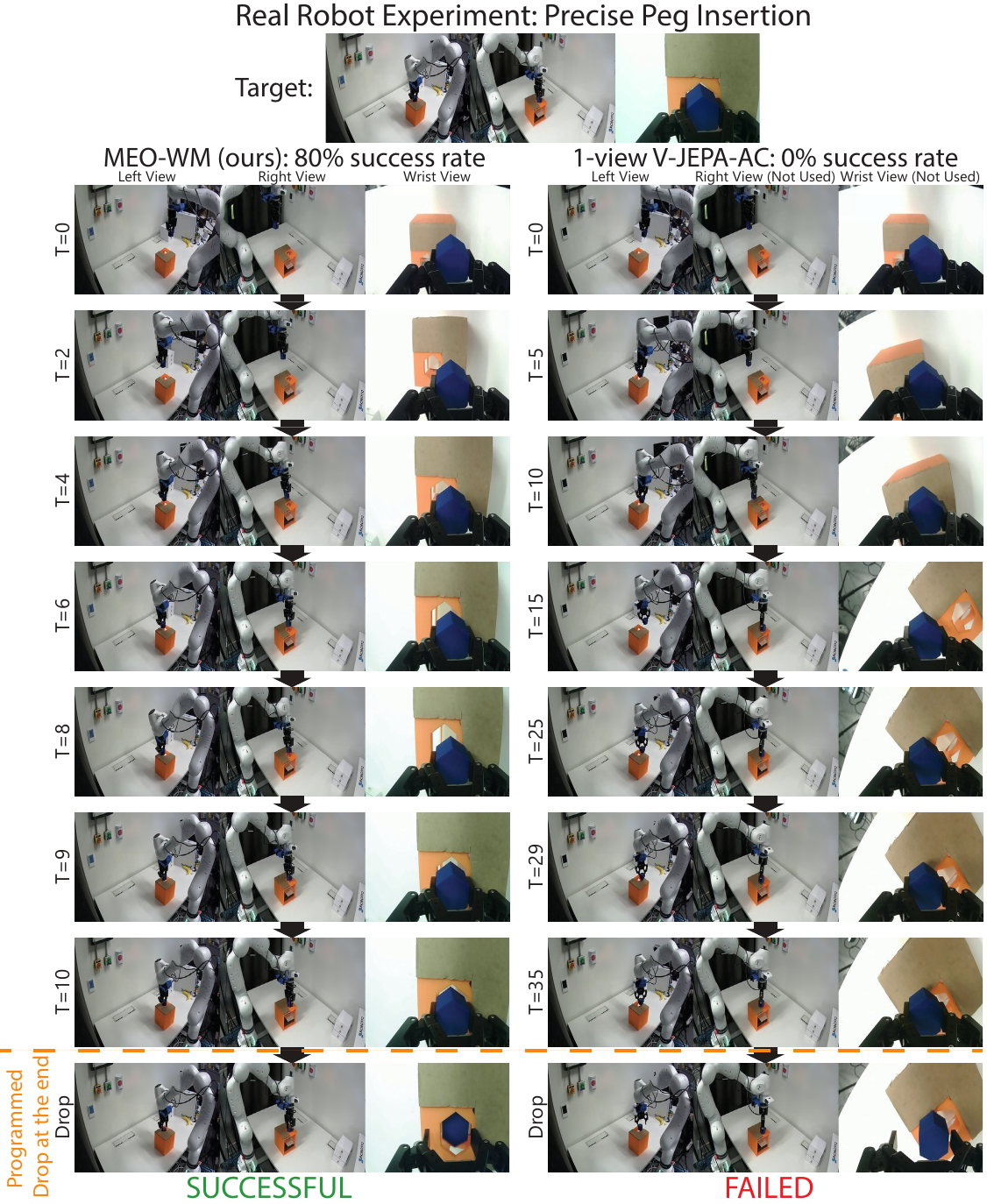}
    \caption{Example trajectories from the precise peg insertion experiment on the real robot, one from each evaluated model. Each model was tested 10 times. The hexagonal peg is initially gripped by the gripper. The gripper is released and the peg is dropped when either the peg gets inside the hole or when the maximum allowed steps are used (35 steps). The success of each trial is determined by whether the peg falls through the hole. This task is extremely challenging because the hole is only 0.2 inches wider than the peg in diameter (as illustrated in Figure~\ref{fig:43illus}). \modelname{}'s high success rate in this task demonstrates its superior capabilities in planning extremely precise and fine-grained adjustments required for this task.}
    \label{suppfig:real-peg}
\end{figure*}

In this experiment, the robot's gripper is initially closed and holding a hexagonal peg. The goal is to move the peg over the hexagonal hole such that when the gripper is released, the peg can be dropped through the hole. The main challenge of this task is that the hole is extremely tight (0.2 inches wider in diameter than the peg), thus requiring extremely precise control of gripper movement. We evaluate both 1-view V-JEPA-AC and \modelname{} on this task. Each model was tested 10 times. The robot is programmed to open the gripper and release the peg either when the gripper reaches the target pose, or when the maximum allowed steps are used (35 steps). The success of each trial is determined by whether the peg falls through the hole. \modelname{} achieved an 80\% success rate while 1-view V-JEPA-AC was never successful. This experiment demonstrates \modelname{}'s superior capabilities in precise 3D position perception and fine-grained action planning. The wrist camera's zoomed-in view over the relative position between the peg and the hole greatly helped in this task. We show an example trajectory planned by each model in Figure~\ref{suppfig:real-peg}.

\subsection{U-shaped task Experiments}
\label{app:dvwexp}

\subsubsection{Automated grasping}
\label{app:autograsp}

The U-shaped grasp-and-move tasks require an intermediate automated grasp. However, it is very difficult to directly use the CEM-generated gripper action to control the gripper, as the action annotations in DROID~\cite{droid} are floating point values but the Robotiq gripper only admits binary commands (open/close). To automate the grasping process in these experiments while keeping the planning process fully zero-shot, we train a very lightweight grasp classifier to determine when to close the gripper: at each step, a ViT model takes encoded V-JEPA-2.1 visual tokens from all 3 current camera views, and outputs a single binary decision on whether to close now or not. The grasp classifier is also trained on the DROID dataset, where we pick frames from successful trajectories only (i.e. trajectories in DROID dataset that are labeled as successfully completing their designated task), and label them as positive if the gripper is not closed yet but will close within 0.25 seconds in the ground truth trajectory. The grasp classifier is not trained for any specific task type or object, thus the whole pipeline with the grasp classifier remains zero-shot. The same grasp classifier is used for all evaluated models. In all of our experiments, for additional robustness, the close-gripper command is issued only when the classifier indicates positive 3 steps in a row. When the close-gripper command is issued, for the next few steps (1 step on real robot and 4 steps in the simulated environment) no planning will occur, the robot arm will not move, and the gripper will close. Planning resumes afterwards. For fairness of comparison, the grasp classifier is shared across all compared methods and is used solely to determine gripper-closing timing; it does not modify the planning objective or provide intermediate subgoals.

\subsubsection{Simulated experiment: Grasp and Move Cube}

\begin{figure*}[p]
    \centering
    \includegraphics[width=1.1\linewidth]{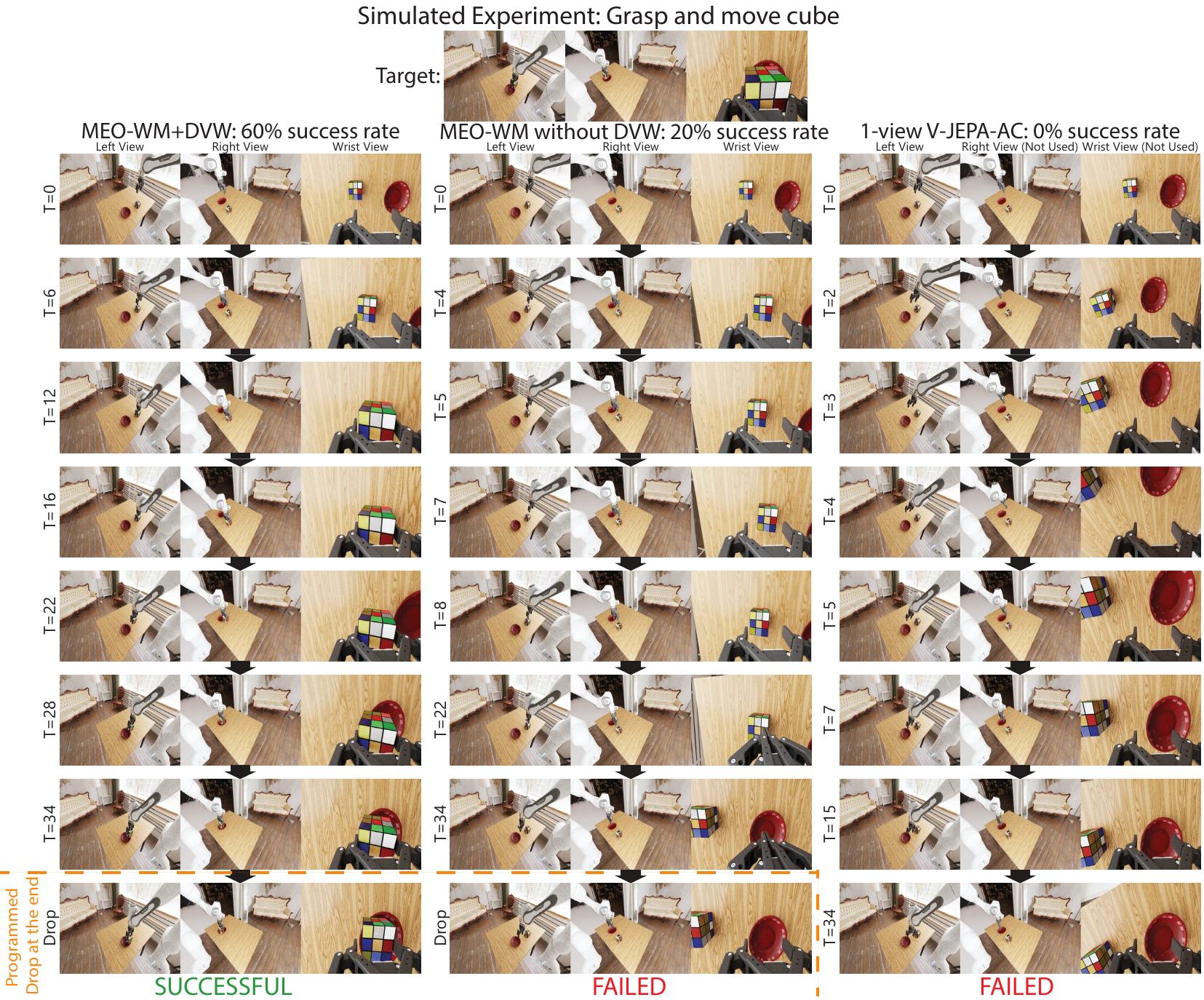}
    \caption{Example trajectories from the grasp and move cube experiment in the simulated environment, one from each evaluated model. Each model was tested 10 times. The task requires the robotic arm to move the gripper to first grasp the cube, then move it towards the red bowl. No intermediate subgoal is provided, and each model must complete the task zero-shot, given only the final target views. The gripper is initially open, and a grasp classifier is used to automatically determine when to close the gripper, and the gripper is automatically opened at the end (after 35 steps). The success of each trial is determined by whether the cube touches the bowl after the gripper is opened. This task is challenging because it requires a U-shaped trajectory, first going right towards the cube to grasp it, then moving left together with the cube. 1-view V-JEPA-AC just picks the greedy approach going towards the bowl without grasping the cube, while \modelname{} without DVW is confused between opposite signals from different views and thus moves back and forth between the two items. With DVW, \modelname{} was able to complete the task at a significantly higher success rate.}
    \label{suppfig:grasp-move-cube}
\end{figure*}

In this simulated experiment, the goal is to move the gripper over the cube, grasp it, then move it towards the red bowl. The gripper is initially open and hangs high above and between the cube and the bowl. We evaluate 1-view V-JEPA-AC, \modelname{} without DVW and \modelname{} with DVW on this task. Each model was tested 10 times. The robot is programmed to close the gripper based on consecutive grasp classification results (as described in Appendix~\ref{app:autograsp}). The robot is manually programmed to release the gripper and end the episode after 35 execution steps. The success of each trial is determined by whether the cube touches the red bowl after it is dropped (a trajectory is considered successful as long as the cube touched the red bowl at least once after being released, even if it rolled away from the red bowl later on). \modelname{} with DVW achieved a 60\% success rate and \modelname{} without DVW was successful 20\% of the time, while single-view V-JEPA-AC baseline was never successful. \modelname{} without DVW is often confused by opposing signals from different views and thus moves back and forth between the two items, until it eventually locks onto either the cube or the bowl and moves toward it. When it locks onto the cube first, sometimes it is able to complete the task by grasping the cube and then moving it towards the bowl (thus \modelname{} without DVW still has a 20\% success rate). With DVW, however, the upweighted wrist view adds more incentive for the model to move towards the cube, resulting in a higher success rate.  1-view V-JEPA-AC just always picks the greedy approach going towards the bowl without grasping the cube. This experiment demonstrates that combining DVW with \modelname{} enables zero-shot planning of U-shaped trajectories. We show an example trajectory planned by each model in Figure~\ref{suppfig:grasp-move-cube}.

\subsubsection{Simulated experiment: Grasp and Move Banana}

\begin{figure*}[p]
    \centering
    \includegraphics[width=1.1\linewidth]{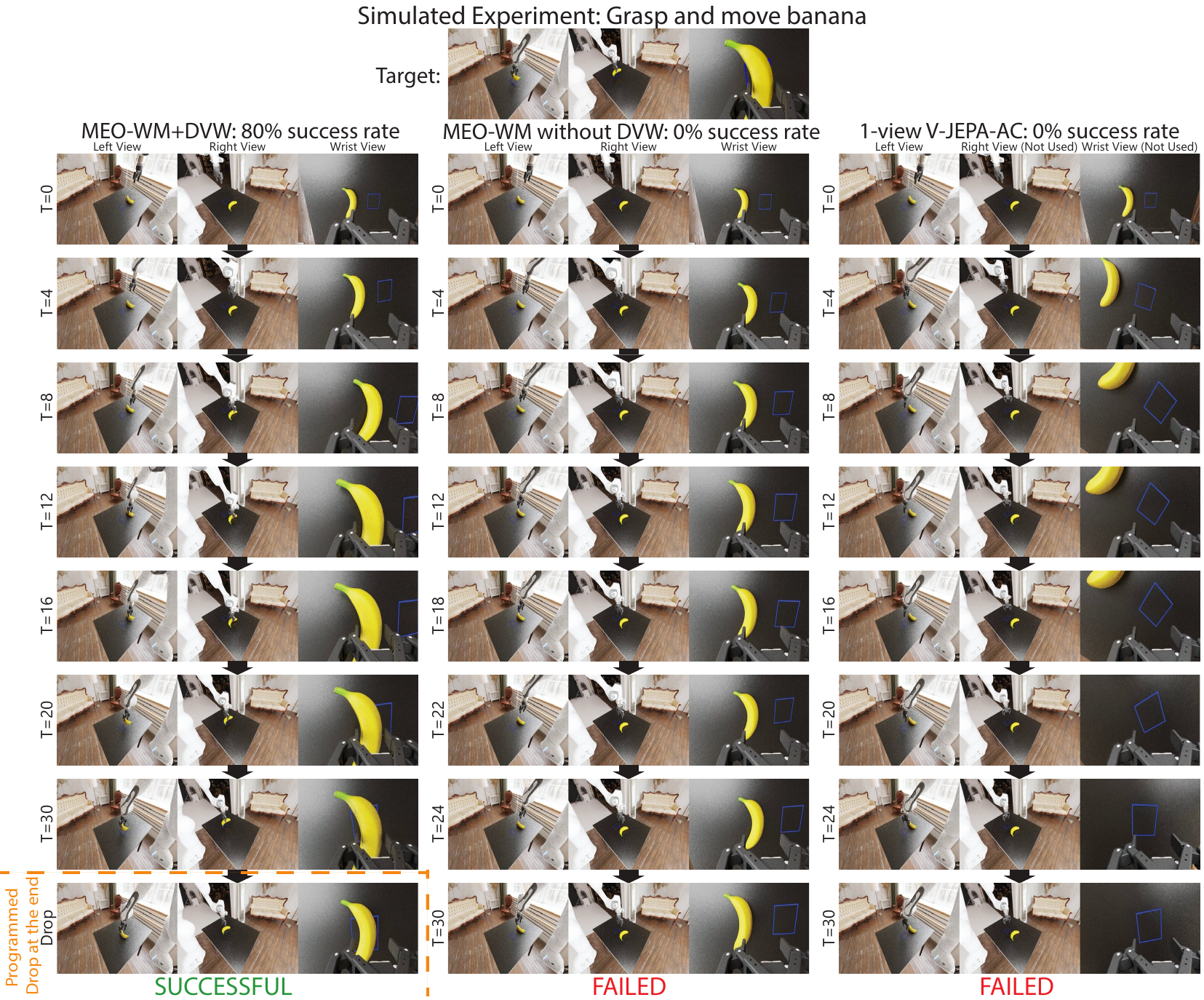}
    \caption{Example trajectories from the grasp and move toy banana experiment in the simulated environment, one from each evaluated model. Each model was tested 10 times. The task requires the robotic arm to move the gripper to first grasp the toy banana, then move it towards the blue square. No intermediate subgoal is provided, and each model must complete the task zero-shot, given only the final target views. The gripper is initially open, and a grasp classifier is used to automatically determine when to close the gripper, and the gripper is automatically opened at the end (after 35 steps). The success of each trial is determined by whether the banana touches the square after the gripper is opened. This task is challenging because it requires a U-shaped trajectory, first going right towards the toy banana to grasp it, then moving left together with the toy banana. 1-view V-JEPA-AC just picks the greedy approach going towards the square without grasping the toy banana, while \modelname{} without DVW is confused between opposite signals from different views and thus moves back and forth between the two items. With DVW, \modelname{} was able to complete the task at a significantly higher success rate.}
    \label{suppfig:grasp-move-banana}
\end{figure*}

In this simulated experiment, the goal is to move the gripper over the banana, grasp it, then move it over the blue square. The gripper is initially open and hangs high above and between the banana and the blue square. We evaluate 1-view V-JEPA-AC, \modelname{} without DVW and \modelname{} with DVW on this task. Each model was tested 10 times. The robot is programmed to close the gripper based on consecutive grasp classification results (as described in Appendix~\ref{app:autograsp}). The robot is manually programmed to release the gripper and end the episode after 35 execution steps. The success of each trial is determined by whether the banana touches the blue square after it is dropped. \modelname{} with DVW achieved an 80\% success rate, while 1-view V-JEPA-AC and \modelname{} without DVW were never successful. \modelname{} without DVW is often confused by opposing signals from different views and thus moves back and forth between the two items. 1-view V-JEPA-AC just always picks the greedy approach going towards the square without grasping the banana. This experiment demonstrates that combining DVW with \modelname{} enables zero-shot planning of U-shaped trajectories. We show an example trajectory planned by each model in Figure~\ref{suppfig:grasp-move-banana}.

\subsubsection{Real Robot Experiment: Grasp and Move Toy Pineapple}

\begin{figure*}[p]
    \centering
    \includegraphics[width=1.1\linewidth]{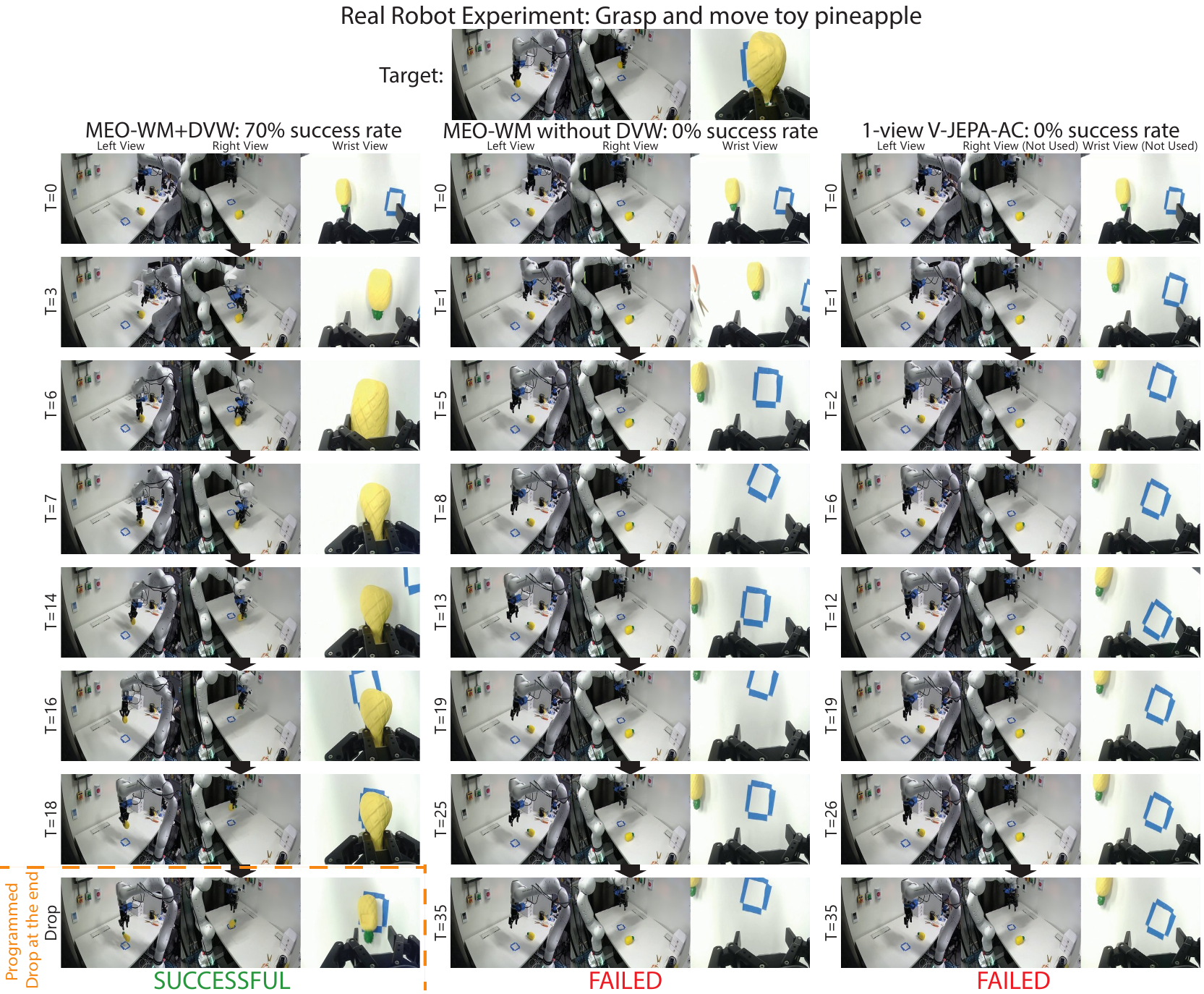}
    \caption{Example trajectories from the grasp and move toy pineapple experiment on the real robot, one from each evaluated model. Each model was tested 10 times. The task requires the robotic arm to move the gripper to first grasp the toy pineapple, then move it towards the blue square. No intermediate subgoal is provided, and each model must complete the task zero-shot, given only the final target views. The gripper is initially open, and a grasp classifier is used to automatically determine when to close the gripper, and the gripper is opened when either the target pose is reached or when the maximum number of steps (35) is reached. The success of each trial is determined by whether the toy pineapple touches the square after the gripper is opened. This task is challenging because it requires a U-shaped trajectory, first going right towards the toy pineapple to grasp it, then moving left together with the toy pineapple. 1-view V-JEPA-AC just picks the greedy approach going towards the square without grasping the toy pineapple, while \modelname{} without DVW is confused between opposite signals from different views and initially moves back and forth between the two items, and becomes locked onto the square later on (incorrect greedy choice). With DVW, \modelname{} was able to complete the task at a significantly higher success rate.}
    \label{suppfig:grasp-move-real}
\end{figure*}

In this experiment, the goal is to move the gripper over the toy pineapple, grasp it, then move it above the blue square. The gripper is initially open and hangs high above and between the toy pineapple and the blue square. We evaluate 1-view V-JEPA-AC, \modelname{} without DVW and \modelname{} with DVW on this task. Each model was tested 10 times. The robot is programmed to close the gripper based on consecutive grasp classification results (as described in Appendix~\ref{app:autograsp}). The robot is manually programmed to release the gripper and end the episode when either the target pose is reached or when the maximum allowed steps are used. The success of each trial is determined by whether the toy pineapple touches the blue square after it is dropped (a trajectory is considered successful as long as the toy pineapple touched the blue square at least once after being released, even if it rolled away from the blue square later on). \modelname{} with DVW achieved a 70\% success rate, while 1-view V-JEPA-AC and \modelname{} without DVW were never successful. 1-view V-JEPA-AC just picks the greedy approach going towards the square without grasping the toy pineapple, while \modelname{} without DVW is confused between opposite signals from different views and initially moves back and forth between the two items, and becomes locked onto the square later on (incorrect greedy choice). This experiment demonstrates that DVW generalizes to real robot environments too, and is able to complete U-shaped trajectory planning on a real robot with high success rate. We show an example trajectory planned by each model in Figure~\ref{suppfig:grasp-move-real}.

%% file: paper.bbl
\begin{thebibliography}{36}
\providecommand{\natexlab}[1]{#1}
\providecommand{\url}[1]{\texttt{#1}}
\expandafter\ifx\csname urlstyle\endcsname\relax
  \providecommand{\doi}[1]{doi: #1}\else
  \providecommand{\doi}{doi: \begingroup \urlstyle{rm}\Url}\fi

\bibitem[Assran et~al.(2023)Assran, Duval, Misra, Bojanowski, Vincent, Rabbat, LeCun, and Ballas]{assran2023ijepa}
Mahmoud Assran, Quentin Duval, Ishan Misra, Piotr Bojanowski, Pascal Vincent, Michael Rabbat, Yann LeCun, and Nicolas Ballas.
\newblock Self-supervised learning from images with a joint-embedding predictive architecture.
\newblock In \emph{Proceedings of the IEEE/CVF Conference on Computer Vision and Pattern Recognition}, pages 15619--15629, 2023.

\bibitem[Assran et~al.(2025)Assran, Bardes, Fan, Garrido, Howes, Komeili, Muckley, Rizvi, Roberts, Sinha, Zholus, Arnaud, Gejji, Martin, Robert~Hogan, Dugas, Bojanowski, Khalidov, Labatut, Massa, Szafraniec, Krishnakumar, Li, Ma, Chandar, Meier, LeCun, Rabbat, and Ballas]{vjepa2}
Mahmoud Assran, Adrien Bardes, David Fan, Quentin Garrido, Russell Howes, Mojtaba Komeili, Matthew Muckley, Ammar Rizvi, Claire Roberts, Koustuv Sinha, Artem Zholus, Sergio Arnaud, Abha Gejji, Ada Martin, Francois Robert~Hogan, Daniel Dugas, Piotr Bojanowski, Vasil Khalidov, Patrick Labatut, Francisco Massa, Marc Szafraniec, Kapil Krishnakumar, Yong Li, Xiaodong Ma, Sarath Chandar, Franziska Meier, Yann LeCun, Michael Rabbat, and Nicolas Ballas.
\newblock V-jepa~2: Self-supervised video models enable understanding, prediction and planning.
\newblock \emph{arXiv preprint arXiv:2506.09985}, 2025.

\bibitem[Bardes et~al.(2024)Bardes, Garrido, Ponce, Chen, Rabbat, LeCun, Assran, and Ballas]{bardes2024vjepa}
Adrien Bardes, Quentin Garrido, Jean Ponce, Xinlei Chen, Michael Rabbat, Yann LeCun, Mido Assran, and Nicolas Ballas.
\newblock Revisiting feature prediction for learning visual representations from video.
\newblock \emph{Transactions on Machine Learning Research}, 2024.

\bibitem[Black et~al.(2024)Black, Nakamoto, Atreya, Walke, Finn, Kumar, and Levine]{black2024susie}
Kevin Black, Mitsuhiko Nakamoto, Pranav Atreya, Homer Walke, Chelsea Finn, Aviral Kumar, and Sergey Levine.
\newblock Zero-shot robotic manipulation with pre-trained image-editing diffusion models.
\newblock In \emph{International Conference on Learning Representations}, 2024.

\bibitem[Brigato et~al.(2026)Brigato, Morand, Str{\o}mmen, Panagiotou, Schmidt, and Mougiakakou]{brigato2026nochampions}
Lorenzo Brigato, Rafael Morand, Knut Str{\o}mmen, Maria Panagiotou, Markus Schmidt, and Stavroula Mougiakakou.
\newblock There are no champions in supervised long-term time series forecasting.
\newblock \emph{Transactions on Machine Learning Research}, 2026.

\bibitem[Bu et~al.(2024)Bu, Zeng, Chen, Yang, Zhou, Yan, Luo, Cui, Ma, and Li]{bu2024clover}
Qingwen Bu, Jia Zeng, Li~Chen, Yanchao Yang, Guyue Zhou, Junchi Yan, Ping Luo, Heming Cui, Yi~Ma, and Hongyang Li.
\newblock Closed-loop visuomotor control with generative expectation for robotic manipulation.
\newblock In \emph{Advances in Neural Information Processing Systems}, volume~37, 2024.

\bibitem[Caron et~al.(2021)Caron, Touvron, Misra, J{\'e}gou, Mairal, Bojanowski, and Joulin]{caron2021emerging}
Mathilde Caron, Hugo Touvron, Ishan Misra, Herv{\'e} J{\'e}gou, Julien Mairal, Piotr Bojanowski, and Armand Joulin.
\newblock Emerging properties in self-supervised vision transformers.
\newblock In \emph{Proceedings of the IEEE/CVF International Conference on Computer Vision (ICCV)}, pages 9650--9660, 2021.
\newblock \doi{10.1109/ICCV48922.2021.00951}.

\bibitem[Du et~al.(2023)Du, Yang, Dai, Dai, Nachum, Tenenbaum, Schuurmans, and Abbeel]{du2023unipi}
Yilun Du, Mengjiao Yang, Bo~Dai, Hanjun Dai, Ofir Nachum, Joshua~B. Tenenbaum, Dale Schuurmans, and Pieter Abbeel.
\newblock Learning universal policies via text-guided video generation.
\newblock In \emph{Advances in Neural Information Processing Systems}, volume~36, 2023.

\bibitem[Guo et~al.(2026)Guo, Shi, Chen, and Finn]{guo2026ctrlworld}
Yanjiang Guo, Lucy~Xiaoyang Shi, Jianyu Chen, and Chelsea Finn.
\newblock {Ctrl-World}: A controllable generative world model for robot manipulation.
\newblock In \emph{International Conference on Learning Representations}, 2026.

\bibitem[Ha and Schmidhuber(2018)]{ha2018worldmodels}
David Ha and J{\"u}rgen Schmidhuber.
\newblock Recurrent world models facilitate policy evolution.
\newblock In \emph{Advances in Neural Information Processing Systems}, volume~31, pages 2451--2463. 2018.

\bibitem[Hafner et~al.(2019)Hafner, Lillicrap, Fischer, Villegas, Ha, Lee, and Davidson]{hafner2019planet}
Danijar Hafner, Timothy Lillicrap, Ian Fischer, Ruben Villegas, David Ha, Honglak Lee, and James Davidson.
\newblock Learning latent dynamics for planning from pixels.
\newblock In \emph{Proceedings of the 36th International Conference on Machine Learning}, pages 2555--2565, 2019.

\bibitem[Hafner et~al.(2020)Hafner, Lillicrap, Ba, and Norouzi]{hafner2020dreamer}
Danijar Hafner, Timothy Lillicrap, Jimmy Ba, and Mohammad Norouzi.
\newblock Dream to control: Learning behaviors by latent imagination.
\newblock In \emph{International Conference on Learning Representations}, 2020.

\bibitem[He et~al.(2018)He, Lin, Liu, Wang, Li, and Han]{he2018amc}
Yihui He, Ji~Lin, Zhijian Liu, Hanrui Wang, Li-Jia Li, and Song Han.
\newblock {AMC}: Automl for model compression and acceleration on mobile devices.
\newblock In \emph{European Conference on Computer Vision}, 2018.

\bibitem[Hou et~al.(2026)Hou, Li, Jia, An, Guo, Leng, Geng, Ze, Harada, Torr, Mees, Pollefeys, Liu, Wu, Abbeel, Malik, Du, and Yang]{hou2026worldmodel}
Bohan Hou, Gen Li, Jindou Jia, Tuo An, Xinying Guo, Sicong Leng, Haoran Geng, Yanjie Ze, Tatsuya Harada, Philip Torr, Oier Mees, Marc Pollefeys, Zhuang Liu, Jiajun Wu, Pieter Abbeel, Jitendra Malik, Yilun Du, and Jianfei Yang.
\newblock World model for robot learning: A comprehensive survey.
\newblock \emph{The International Journal of Robotics Research}, 2026.
\newblock \doi{10.1177/02783649261488980}.
\newblock \url{https://doi.org/10.1177/02783649261488980}.

\bibitem[Hu et~al.(2025)Hu, Guo, Wang, Chen, Wang, Zhang, Sreenath, Lu, and Chen]{hu2025vpp}
Yucheng Hu, Yanjiang Guo, Pengchao Wang, Xiaoyu Chen, Yen-Jen Wang, Jianke Zhang, Koushil Sreenath, Chaochao Lu, and Jianyu Chen.
\newblock Video prediction policy: A generalist robot policy with predictive visual representations.
\newblock In \emph{Proceedings of the 42nd International Conference on Machine Learning}, volume 267 of \emph{Proceedings of Machine Learning Research}, pages 24328--24346. PMLR, 2025.

\bibitem[Jain et~al.(2026)]{jain_sim_evals}
Arhan Jain et~al.
\newblock {DROID Sim Evaluation}.
\newblock \url{https://github.com/arhanjain/sim-evals}, 2026.
\newblock GitHub repository.

\bibitem[Khazatsky et~al.(2024)Khazatsky, Pertsch, Nair, Balakrishna, Dasari, Karamcheti, Nasiriany, Srirama, Chen, Ellis, Fagan, Hejna, Itkina, Lepert, Ma, Miller, Wu, Belkhale, Dass, Ha, Jain, Lee, Lee, Memmel, Park, Radosavovic, Wang, Zhan, Black, Chi, Hatch, Lin, Lu, Mercat, Rehman, Sanketi, Sharma, Simpson, Vuong, Walke, Wulfe, Xiao, Yang, Yavary, Zhao, Agia, Baijal, Castro, Chen, Chen, Chung, Drake, Foster, Gao, Guizilini, Herrera, Heo, Hsu, Hu, Irshad, Jackson, Le, Li, Lin, Lin, Ma, Maddukuri, Mirchandani, Morton, Nguyen, O'Neill, Scalise, Seale, Son, Tian, Tran, Wang, Wu, Xie, Yang, Yin, Zhang, Bastani, Berseth, Bohg, Goldberg, Gupta, Gupta, Jayaraman, Lim, Malik, Mart{\'i}n-Mart{\'i}n, Ramamoorthy, Sadigh, Song, Wu, Yip, Zhu, Kollar, Levine, and Finn]{droid}
Alexander Khazatsky, Karl Pertsch, Suraj Nair, Ashwin Balakrishna, Sudeep Dasari, Siddharth Karamcheti, Soroush Nasiriany, Mohan~Kumar Srirama, Lawrence~Yunliang Chen, Kirsty Ellis, Peter~David Fagan, Joey Hejna, Masha Itkina, Marion Lepert, Yecheng~Jason Ma, Patrick~Tree Miller, Jimmy Wu, Suneel Belkhale, Shivin Dass, Huy Ha, Arhan Jain, Abraham Lee, Youngwoon Lee, Marius Memmel, Sungjae Park, Ilija Radosavovic, Kaiyuan Wang, Albert Zhan, Kevin Black, Cheng Chi, Kyle~Beltran Hatch, Shan Lin, Jingpei Lu, Jean Mercat, Abdul Rehman, Pannag~R. Sanketi, Archit Sharma, Cody Simpson, Quan Vuong, Homer~Rich Walke, Blake Wulfe, Ted Xiao, Jonathan~Heewon Yang, Arefeh Yavary, Tony~Z. Zhao, Christopher Agia, Rohan Baijal, Mateo~Guaman Castro, Daphne Chen, Qiuyu Chen, Trinity Chung, Jaimyn Drake, Ethan~Paul Foster, Jensen Gao, Vitor Guizilini, David~Antonio Herrera, Minho Heo, Kyle Hsu, Jiaheng Hu, Muhammad~Zubair Irshad, Donovon Jackson, Charlotte Le, Yunshuang Li, Kevin Lin, Roy Lin, Zehan Ma, Abhiram Maddukuri, Suvir
  Mirchandani, Daniel Morton, Tony Nguyen, Abigail O'Neill, Rosario Scalise, Derick Seale, Victor Son, Stephen Tian, Emi Tran, Andrew~E. Wang, Yilin Wu, Annie Xie, Jingyun Yang, Patrick Yin, Yunchu Zhang, Osbert Bastani, Glen Berseth, Jeannette Bohg, Ken Goldberg, Abhinav Gupta, Abhishek Gupta, Dinesh Jayaraman, Joseph~J. Lim, Jitendra Malik, Roberto Mart{\'i}n-Mart{\'i}n, Subramanian Ramamoorthy, Dorsa Sadigh, Shuran Song, Jiajun Wu, Michael~C. Yip, Yuke Zhu, Thomas Kollar, Sergey Levine, and Chelsea Finn.
\newblock Droid: A large-scale in-the-wild robot manipulation dataset.
\newblock \emph{arXiv preprint arXiv:2403.12945}, 2024.

\bibitem[Li et~al.(2023)Li, Li, Savarese, and Hoi]{li2023blip2}
Junnan Li, Dongxu Li, Silvio Savarese, and Steven Hoi.
\newblock {BLIP-2}: Bootstrapping language-image pre-training with frozen image encoders and large language models.
\newblock In \emph{Proceedings of the 40th International Conference on Machine Learning}, volume 202 of \emph{Proceedings of Machine Learning Research}, pages 19730--19742. PMLR, 2023.
\newblock \url{https://proceedings.mlr.press/v202/li23q.html}.

\bibitem[Li et~al.(2025)Li, Gao, Sadigh, and Song]{li2025uva}
Shuang Li, Yihuai Gao, Dorsa Sadigh, and Shuran Song.
\newblock Unified video action model.
\newblock In \emph{Proceedings of Robotics: Science and Systems}, Los Angeles, CA, USA, June 2025.
\newblock \doi{10.15607/RSS.2025.XXI.074}.

\bibitem[Li et~al.(2026)Li, Wu, Han, Cai, and Du]{structured4d}
Zhiyi Li, Peilin Wu, Xiaoshen Han, Ruojin Cai, and Yilun Du.
\newblock Structured 4d latent predictive model for robot planning.
\newblock \emph{arXiv preprint arXiv:2607.01166}, 2026.

\bibitem[Liao et~al.(2025)Liao, Zhou, Huang, Yang, Chen, Jiang, Hu, Cai, Liu, Luo, Chen, Yan, Yao, and Ren]{liao2025genie}
Yue Liao, Pengfei Zhou, Siyuan Huang, Donglin Yang, Shengcong Chen, Yuxin Jiang, Yue Hu, Jingbin Cai, Si~Liu, Jianlan Luo, Liliang Chen, Shuicheng Yan, Maoqing Yao, and Guanghui Ren.
\newblock Genie envisioner: A unified world foundation platform for robotic manipulation.
\newblock \emph{arXiv preprint arXiv:2508.05635}, 2025.

\bibitem[Liu et~al.(2025)Liu, Wu, Li, Tan, Chen, Wang, Xu, Su, and Zhu]{liu2024rdt}
Songming Liu, Lingxuan Wu, Bangguo Li, Hengkai Tan, Huayu Chen, Zhengyi Wang, Ke~Xu, Hang Su, and Jun Zhu.
\newblock {RDT-1B}: A diffusion foundation model for bimanual manipulation.
\newblock In \emph{International Conference on Learning Representations}, 2025.

\bibitem[Maes et~al.(2026)Maes, Le~Lidec, Scieur, LeCun, and Balestriero]{maes2026lewm}
Lucas Maes, Quentin Le~Lidec, Damien Scieur, Yann LeCun, and Randall Balestriero.
\newblock {LeWorldModel}: Stable end-to-end joint-embedding predictive architecture from pixels.
\newblock \emph{arXiv preprint arXiv:2603.19312}, 2026.

\bibitem[Mittal et~al.(2025)Mittal, Roth, Tigue, et~al.]{mittal2025isaaclab}
Mayank Mittal, Pascal Roth, James Tigue, et~al.
\newblock Isaac lab: A gpu-accelerated simulation framework for multi-modal robot learning.
\newblock \emph{arXiv preprint arXiv:2511.04831}, 2025.
\newblock \url{https://arxiv.org/abs/2511.04831}.

\bibitem[Mur-Labadia et~al.(2026)Mur-Labadia, Muckley, Bar, Assran, Sinha, Rabbat, LeCun, Ballas, and Bardes]{vjepa21}
Lorenzo Mur-Labadia, Matthew Muckley, Amir Bar, Mahmoud Assran, Koustuv Sinha, Michael Rabbat, Yann LeCun, Nicolas Ballas, and Adrien Bardes.
\newblock V-jepa 2.1: Unlocking dense features in video self-supervised learning.
\newblock \emph{arXiv preprint arXiv:2603.14482}, 2026.

\bibitem[Nilavadi et~al.(2026)Nilavadi, R{\"o}mer, Reuss, Krawez, J{\"u}lg, Schoellig, Lioutikov, and Burgard]{duetdino}
Nisarga Nilavadi, Ralf R{\"o}mer, Moritz Reuss, Michael Krawez, Tobias J{\"u}lg, Angela~P. Schoellig, Rudolf Lioutikov, and Wolfram Burgard.
\newblock {DUET-DINO}: Simultaneous cross-view world modeling for latent planning in robot manipulation.
\newblock \emph{arXiv preprint arXiv:2609.10506}, 2026.

\bibitem[NVIDIA et~al.(2025)NVIDIA, Agarwal, Ali, Bala, Balaji, Barker, Cai, Chattopadhyay, Chen, Cui, Ding, Dworakowski, Fan, Fenzi, Ferroni, Fidler, Fox, Ge, Ge, Gu, Gururani, He, Huang, Huffman, Jannaty, Jin, Kim, Kl{\'a}r, Lam, Lan, Leal-Taixe, Li, Li, Lin, Lin, Ling, Liu, Liu, Luo, Ma, Mao, Mo, Mousavian, Nah, Niverty, Page, Paschalidou, Patel, Pavao, Ramezanali, Reda, Ren, Sabavat, Schmerling, Shi, Stefaniak, Tang, Tchapmi, Tredak, Tseng, Varghese, Wang, Wang, Wang, Wang, Wei, Wei, Wu, Xu, Yang, Yen-Chen, Zeng, Zeng, Zhang, Zhang, Zhang, Zhao, and Zolkowski]{nvidia2025cosmos}
NVIDIA, Niket Agarwal, Arslan Ali, Maciej Bala, Yogesh Balaji, Erik Barker, Tiffany Cai, Prithvijit Chattopadhyay, Yongxin Chen, Yin Cui, Yifan Ding, Daniel Dworakowski, Jiaojiao Fan, Michele Fenzi, Francesco Ferroni, Sanja Fidler, Dieter Fox, Songwei Ge, Yunhao Ge, Jinwei Gu, Siddharth Gururani, Ethan He, Jiahui Huang, Jacob Huffman, Pooya Jannaty, Jingyi Jin, Seung~Wook Kim, Gergely Kl{\'a}r, Grace Lam, Shiyi Lan, Laura Leal-Taixe, Anqi Li, Zhaoshuo Li, Chen-Hsuan Lin, Tsung-Yi Lin, Huan Ling, Ming-Yu Liu, Xian Liu, Alice Luo, Qianli Ma, Hanzi Mao, Kaichun Mo, Arsalan Mousavian, Seungjun Nah, Sriharsha Niverty, David Page, Despoina Paschalidou, Zeeshan Patel, Lindsey Pavao, Morteza Ramezanali, Fitsum Reda, Xiaowei Ren, Vasanth Rao~Naik Sabavat, Ed~Schmerling, Stella Shi, Bartosz Stefaniak, Shitao Tang, Lyne Tchapmi, Przemek Tredak, Wei-Cheng Tseng, Jibin Varghese, Hao Wang, Haoxiang Wang, Heng Wang, Ting-Chun Wang, Fangyin Wei, Xinyue Wei, Jay~Zhangjie Wu, Jiashu Xu, Wei Yang, Lin Yen-Chen, Xiaohui Zeng,
  Yu~Zeng, Jing Zhang, Qinsheng Zhang, Yuxuan Zhang, Qingqing Zhao, and Artur Zolkowski.
\newblock Cosmos world foundation model platform for physical ai.
\newblock \emph{arXiv preprint arXiv:2501.03575}, 2025.

\bibitem[{Octo Model Team} et~al.(2024){Octo Model Team}, Ghosh, Walke, Pertsch, Black, Mees, Dasari, Hejna, Xu, Luo, Kreiman, Tan, Chen, Sanketi, Vuong, Xiao, Sadigh, Finn, and Levine]{octo2024}
{Octo Model Team}, Dibya Ghosh, Homer Walke, Karl Pertsch, Kevin Black, Oier Mees, Sudeep Dasari, Joey Hejna, Charles Xu, Jianlan Luo, Tobias Kreiman, You~Liang Tan, Lawrence~Yunliang Chen, Pannag Sanketi, Quan Vuong, Ted Xiao, Dorsa Sadigh, Chelsea Finn, and Sergey Levine.
\newblock Octo: An open-source generalist robot policy.
\newblock In \emph{Proceedings of Robotics: Science and Systems}, Delft, Netherlands, 2024.

\bibitem[Oquab et~al.(2024)Oquab, Darcet, Moutakanni, Vo, Szafraniec, Khalidov, Fernandez, Haziza, Massa, El-Nouby, Assran, Ballas, Galuba, Howes, Huang, Li, Misra, Rabbat, Sharma, Synnaeve, Xu, J{\'e}gou, Mairal, Labatut, Joulin, and Bojanowski]{oquab2023dinov2}
Maxime Oquab, Timoth{\'e}e Darcet, Th{\'e}o Moutakanni, Huy~V. Vo, Marc Szafraniec, Vasil Khalidov, Pierre Fernandez, Daniel Haziza, Francisco Massa, Alaaeldin El-Nouby, Mido Assran, Nicolas Ballas, Wojciech Galuba, Russell Howes, Po-Yao Huang, Shang-Wen Li, Ishan Misra, Michael Rabbat, Vasu Sharma, Gabriel Synnaeve, Hu~Xu, Herv{\'e} J{\'e}gou, Julien Mairal, Patrick Labatut, Armand Joulin, and Piotr Bojanowski.
\newblock {DINOv2}: Learning robust visual features without supervision.
\newblock \emph{Transactions on Machine Learning Research}, 2024.
\newblock \url{https://openreview.net/forum?id=a68SUt6zFt}.

\bibitem[Rubinstein(1997)]{rubinstein1997optimization}
Reuven~Y. Rubinstein.
\newblock Optimization of computer simulation models with rare events.
\newblock \emph{European Journal of Operational Research}, 99\penalty0 (1):\penalty0 89--112, 1997.
\newblock \doi{10.1016/S0377-2217(96)00385-2}.

\bibitem[Terver et~al.(2025)Terver, Yang, Ponce, Bardes, and LeCun]{terver2025physicalplanning}
Basile Terver, Tsung-Yen Yang, Jean Ponce, Adrien Bardes, and Yann LeCun.
\newblock What drives success in physical planning with joint-embedding predictive world models?, 2025.

\bibitem[Wang et~al.(2026)Wang, Bounou, Zhou, Balestriero, Rudner, LeCun, and Ren]{wang2026straightening}
Ying Wang, Oumayma Bounou, Gaoyue Zhou, Randall Balestriero, Tim G.~J. Rudner, Yann LeCun, and Mengye Ren.
\newblock Temporal straightening for latent planning.
\newblock \emph{arXiv preprint arXiv:2603.12231}, 2026.

\bibitem[Zhang et~al.(2026)Zhang, Terver, Zholus, Chitnis, Sutaria, Assran, Balestriero, Bar, Bardes, LeCun, and Ballas]{zhang2026hierarchical}
Wancong Zhang, Basile Terver, Artem Zholus, Soham Chitnis, Harsh Sutaria, Mido Assran, Randall Balestriero, Amir Bar, Adrien Bardes, Yann LeCun, and Nicolas Ballas.
\newblock Hierarchical planning with latent world models.
\newblock \emph{arXiv preprint arXiv:2604.03208}, 2026.

\bibitem[Zholus et~al.(2026)Zholus, Beltran-Velez, Yuan, Chandar, Nagarajan, Severo, Sinha, Drozdzal, Romero~Soriano, Bohg, Ballas, and Assran]{zholus2026robojepa}
Artem Zholus, Nicolas Beltran-Velez, Jianhao Yuan, Sarath Chandar, Tushar Nagarajan, Daniel Severo, Koustuv Sinha, Michal Drozdzal, Adriana Romero~Soriano, Jeannette Bohg, Nicolas Ballas, and Mahmoud Assran.
\newblock Robojepa: Scaling robotic latent world models.
\newblock \emph{arXiv preprint arXiv:2610.10515}, 2026.
\newblock \doi{10.48550/arXiv.2610.10515}.
\newblock \url{https://arxiv.org/abs/2610.10515}.

\bibitem[Zhou et~al.(2025)Zhou, Pan, LeCun, and Pinto]{zhou2025dinowm}
Gaoyue Zhou, Hengkai Pan, Yann LeCun, and Lerrel Pinto.
\newblock {DINO-WM}: World models on pre-trained visual features enable zero-shot planning.
\newblock In \emph{Proceedings of the 42nd International Conference on Machine Learning}, volume 267 of \emph{Proceedings of Machine Learning Research}, pages 79115--79135. PMLR, 2025.

\bibitem[Zhu et~al.(2025)Zhu, Yu, Feng, Burchfiel, Shah, and Gupta]{zhu2025uwm}
Chuning Zhu, Raymond Yu, Siyuan Feng, Benjamin Burchfiel, Paarth Shah, and Abhishek Gupta.
\newblock Unified world models: Coupling video and action diffusion for pretraining on large robotic datasets.
\newblock In \emph{Proceedings of Robotics: Science and Systems}, 2025.

\end{thebibliography}
